%% file: arxiv.tex
\pdfoutput=1
\documentclass{article}
\usepackage{arxiv}
\usepackage{times}
\usepackage{natbib}
\usepackage{xcolor}

\usepackage{amsmath,amssymb,amsfonts}
\usepackage{bm}
\usepackage{graphicx}
\usepackage{booktabs}
\usepackage{multirow}
\usepackage{makecell}
\usepackage{tabularx}
\usepackage{longtable}
\usepackage{subcaption}
\usepackage{placeins}

\usepackage{adjustbox}
\usepackage{letltxmacro}
\LetLtxMacro{\ORIGincludegraphics}{\includegraphics}
\renewcommand{\includegraphics}[2][]{%
  \adjustbox{max width=\linewidth,max totalheight=0.85\textheight,%
             keepaspectratio}{\ORIGincludegraphics[#1]{#2}}}

\usepackage{hyperref}
\usepackage{url}

\title{Interpretable backdoor detection using sparse concept representations}

\author{
  Eirik Reiestad \\
  NTNU \\
  \texttt{eirik.reiestad@ntnu.no} \\
  \And
  Jacob Lysnæs-Larsen \\
  NTNU \\
  \texttt{jacob.lysnas-larsen@ntnu.no} \\
  \And
  Inga Strümke \\
  NTNU \\
  \texttt{inga.strumke@ntnu.no} \\
}
\date{}

\begin{document}

\maketitle

\begin{abstract}
Inference-time backdoor detection methods aim to identify model inputs that contain a hidden trigger. 
However, few explain \emph{why} an input is flagged as poisoned.
Without such explanations, the detector's decisions are difficult to audit, contest, and learn from.
To address this, we propose VARDE (Verdict Attribution via Representation DEcomposition), a backdoor detection method that uses human-interpretable concepts.
VARDE transforms the activations into such concepts using a sparse autoencoder at every layer.
The verdict is based on the Mahalanobis distance between present concepts and the estimated class-conditional distribution of concepts.
The distance decomposes additively over concepts, providing an exact value of how much a particular concept at a specific layer contributed to the verdict. For CNNs, this decomposition maps onto the model's input space; each concept's contribution splits exactly across spatial locations, yielding a concept map that localises it in the input.
VARDE is computationally efficient, as the single forward pass producing the model prediction also yields the verdict and its explanation.
We show for a variety of image classification datasets how VARDE explains its verdict while being competitive with state-of-the-art inference-time detectors.
We also compare VARDE against Grad-CAM, commonly used in backdoor detection. 
VARDE's concept maps are more faithful than Grad-CAM's saliency maps, concentrating more strongly on regions the backdoor depends on.
\end{abstract}

\FloatBarrier

\input{figures/abstract}

\section{Introduction}
\label{sec:introduction}
Due to the non-interpretable nature of deep neural networks, intentionally malicious modifications serving as backdoors can be difficult to detect and thereby go unnoticed during model deployment.
In the machine learning as a service (MLaaS) setting~\citep{ribeiroMLaaSMachineLearning2015}, third parties have the opportunity to inject backdoors into neural network models~\citep{guBadNetsIdentifyingVulnerabilities2019} unbeknownst to the deployer of the model.
Backdoors are often injected by training on poisoned data~\citep{liBackdoorLearningSurvey2024}, resulting in a model that behaves normally on clean inputs but predicts an attacker-chosen output whenever an input carries a specific trigger~\citep{chenTargetedBackdoorAttacks2017, guBadNetsIdentifyingVulnerabilities2019}.
Because the model behaves normally on clean inputs, even a compromised model retains high clean accuracy; detection therefore cannot rely on black-box performance evaluation, and must instead target the model's parameters or internal representations.

The threat of backdoor attacks has motivated a range of defence methods~\citep{baiBackdoorAttackDefense2025}.
In this paper, we present a detector belonging to the inference-time family, where individual inputs are screened before the model prediction is trusted. 
Among these, we focus on detectors that require only a single forward pass of the model.
This is attractive in practice as it requires no model retraining, composes with any upstream defence, and applies to deployed models whose training pipeline can no longer be audited.

Existing inference-time detectors, such as~\citet{huangOrionOnlineBackdoor2023, maBeatrixResurrectionsRobust2023}, produce a scalar anomaly score and a binary verdict. 
However, these detectors provide little information beyond the verdict itself: they do not indicate what caused the anomaly, where in the network it arises, or whether it resembles a known trigger pattern.
Particularly in safety-critical domains, this is insufficient. 
Consider, for illustration, autonomous driving: if a stop sign causes the vehicle to accelerate, useful information should contain a reason for the behaviour. 
In the presence of a trigger on the stop sign, such information would entail what distinguishes this particular stop sign from a clean one.
Interpretability of this kind would help separate ordinary model failure, typically due to distribution shift or spurious correlations, from an injected trigger that an adversary controls.
If the test statistic that constitutes the verdict could be decomposed into interpretable parts, no separate explainer would be needed.

Interpretability-guided defences, on the other hand, trace backdoor behaviour to critical neurons and paths inside the model~\citep{jiangInterpretabilityGuidedDefenseBackdoor2022, jiangCriticalPathBasedBackdoor2024}.
However, individual neurons are often polysemantic~\citep{ZoomIntroductionCircuits, elhageToyModelsSuperposition2022}, meaning that single neurons are likely to encode both the backdoor trigger and unrelated features, and their activation alone cannot be used to distinguish the two.
We therefore turn to sparse autoencoders (SAEs). 
These can be trained to encode the activations of a layer into a sparse set of monosemantic units to which we refer as \emph{concepts} and which frequently correspond to human-interpretable patterns~\citep{cunninghamSparseAutoencodersFind2023}.

Addressing the lack of intrinsically interpretable backdoor detection methods, we introduce VARDE (Verdict Attribution via Representation DEcomposition), an inference-time backdoor detector whose verdict is directly decomposable into human-interpretable concepts.
At each layer, a trained SAE transforms the activations to human-interpretable concepts.
VARDE then scores each input by the squared Mahalanobis distance between its concepts and the clean class-conditional distribution.
Each distance yields a $p$-value, combined into a single statistic using Brown's method, which accounts for dependence between layers.
This construction gives an exact additive decomposition of the statistic into per layer--concept contributions.
Each contribution states how much a specific concept at a specific layer affected the verdict and in which direction.
At convolutional layers, the same contribution maps back to the input space to produce a \emph{concept map}.
The contributions are therefore not an approximation of the detector but they are the detector itself.

This work makes the following contributions:
\begin{itemize}
     \item A presentation of VARDE, an inference-time backdoor detection method whose test statistic admits an exact additive decomposition over layer--concept pairs, making every verdict interpretable.
     \item An evaluation of VARDE against state-of-the-art inference-time detectors across various attacks, datasets, and architectures.
     \item An analysis of the verdict attributions demonstrating that flagged inputs can be interpreted via concepts consistent with the injected triggers.
     \item An evaluation of the concept map quantifying how well it captures the regions the backdoor depends on, including a comparison using Grad-CAM as a baseline.
\end{itemize}

\section{Related work}
Defences against backdoor attacks are commonly grouped by where they act in the model pipeline~\citep{baiBackdoorAttackDefense2025}. 
Training-time defences sanitise the data or the model before deployment \citep{liuFinePruningDefendingBackdooring2018, tranSpectralSignaturesBackdoor2018, chenDetectingBackdoorAttacks2018, tangDemonVariantStatistical}, but presuppose access to the training set or to the pipeline that produced the weights. 
The MLaaS setting assumes that the deployer has access to neither the training set nor the training pipeline. 
Inference-time defences close this gap by screening individual inputs when the model is in use \citep{gaoSTRIPDefenceTrojan2019, chouSentiNetDetectingLocalized2020a, doanFebruusInputPurification2020, huangOrionOnlineBackdoor2023, maBeatrixResurrectionsRobust2023}. 
Early work in this family measures the stability of the prediction under repeated perturbation of the input \citep{gaoSTRIPDefenceTrojan2019, wuAdversarialNeuronPruning}, which requires multiple forward passes per query. 
This, however, is not affordable if responsiveness or available computational resources are constrained. 
Defences that need only a few \citep{xueDetectingBackdoorDeep2023} or no \citep{huangOrionOnlineBackdoor2023, maBeatrixResurrectionsRobust2023, ahlersKillItFIRE2026} additional passes avoid this cost. 
Such defences can instead read the model's internal representations~\citep{maBeatrixResurrectionsRobust2023} or track how the layer-wise prediction changes during the forward pass~\citep{huangOrionOnlineBackdoor2023}.
We work in the inference-time setting, and restrict ourselves throughout to detectors that add no forward passes beyond the one the model prediction requires.

\citet{tranSpectralSignaturesBackdoor2018, chenDetectingBackdoorAttacks2018} were among the first to show that triggers leave distinct traces in activation space, though both operate on the training dataset.
\citet{maBeatrixResurrectionsRobust2023} move this to inference time, learning class-conditional statistics from clean inputs and flagging inputs whose activation patterns deviate. 
We use the Mahalanobis distance as a score for such deviation, and two prior works have explored a methodology similar to ours.
\citet{leeSimpleUnifiedFramework} take a multi-layer approach, fitting a class-conditional Gaussian after every residual block but tying the covariance across classes, so deviations are measured against pooled rather than class-specific variation.
\citet{xianUnifiedDetectionFramework} calibrate a conformal threshold on a clean validation split to hold the false positive rate at a chosen level, but score only the penultimate layer against a single shrunk-covariance Mahalanobis distance fitted to all clean data at once rather than per class.
Each approach collapses either the classes or the layers, and \citet{xianUnifiedDetectionFramework} collapse both.
Our approach retains both: per-class covariances and per-layer distances over concept projections rather than raw activations.

Although backdoor detection methods often return a scalar score without any explanation for the verdict, work has been done on combining backdoor detection with explanation methods.
Grad-CAM dominates this space: it has been used to produce the signal itself \citep{chouSentiNetDetectingLocalized2020a, chenFeatureDistractionBased2024, shuhanModelInterpretabilityBasedDefense2024}, and to purify the input before it reaches the model \citep{doanFebruusInputPurification2020, houMitigatingBackdoorAttack2022, chenKnowledgeDistillationBased2023}.
Less commonly, others read internal structure, using critical neurons and activation paths, to detect backdoored models~\citep{jiangInterpretabilityGuidedDefenseBackdoor2022, jiangCriticalPathBasedBackdoor2024}. 
The Grad-CAM-based defences do explain individual inputs, but through a post-hoc backward pass that attributes the classifier's prediction rather than the detector's decision.
Neuron- and path-based methods, like trigger inversion~\citep{wangNeuralCleanseIdentifying2019}, which recovers an input-space trigger validated by its attack success rate, instead explain the model, not any particular input.
Either way, why the detector flagged a particular input remains unanswered.
We attribute this to how the task is posed: 
Detection is treated as a decision problem, so the statistic is optimised for separability between clean and poisoned inputs and never required to be interpretable.

To make the detector's verdict interpretable, we need a representation in which its score can be decomposed into meaningful components.
Concepts are a better fit for this purpose than pixel importance, as humans do not think in terms of pixels but rather high-level concepts, which is also the motivation for a long-standing use of concepts for model explanation~\citep{kimInterpretabilityFeatureAttribution, felCRAFTConceptRecursive2023, yuksekgonulPosthocConceptBottleneck2023}.
Individual neurons sometimes represent meaningful concepts~\citep{bauNetworkDissectionQuantifying2017}. 
However, they are often polysemantic, encoding multiple unrelated concepts rather than a single human-interpretable concept~\citep{elhageToyModelsSuperposition2022}. 
Concept whitening addresses this by construction, decorrelating the latent space and rotating its axes so that each aligns with a concept supplied through labelled examples~\citep{chenConceptWhiteningInterpretable2020}.
Sparse autoencoders, on the other hand, recover interpretable directions without supervision~\citep{cunninghamSparseAutoencodersFind2023}.

\citet{choiConceptbasedExplanationsOutOfDistribution2023} explain out-of-distribution detectors using concepts, selecting concepts to maximise a detection completeness score~\citep{yehCompletenessawareConceptBasedExplanations}. 
The explanation, however, is produced by a surrogate that reconstructs the layer representation from concept scores, so its fidelity to the original detector is approximate.
Their concepts are also optimised against a specific detector and require auxiliary out-of-distribution data.
We instead attribute the detector's own statistic, exactly, in the forward pass and without additional data: the Mahalanobis distance is a quadratic form in the concept vector and splits exactly over concepts at each layer, so the decomposition is an identity rather than an estimate.
To our knowledge, no existing backdoor detection method uses a test statistic that decomposes exactly over concepts.
Our approach follows the standpoint advocated by \citet{rudinStopExplainingBlack2019}:
Rather than explaining a black-box detector post hoc, we build a detector whose verdict is interpretable by construction.

\section{Method}\label{sec:method}
\subsection{Assumptions and notation}
We consider a threat scenario in which an adversary has manipulated a neural network to misclassify inputs containing a trigger to a single attacker-chosen target class, while maintaining correct predictions on clean inputs.
The attacker controls the training data, training procedure, and model weights of the model, but must deliver a standard architecture, so the backdoor lives in the weights alone.
In the adaptive setting, the attacker knows VARDE in full but has no access to the defender's SAEs, class profiles or clean data.
The defender has white-box access to the model, meaning that all weights and intermediate activations are fully accessible, and a set of clean data.
The defender has no knowledge of the trigger pattern, the attacker-chosen target class, or which training data were poisoned.

We consider a standard supervised classification setting where the model input is $\mathbf{x} \in \mathcal{X}$ and the target predictions  $y \in \mathcal{Y} = \{1, \dots, K\}$.
Let $f : \mathcal{X} \rightarrow \mathbb{R}^K$ be a classifier with $K$ classes returning logits, trained on a potentially poisoned dataset $\mathcal{D}_{\text{train}} = \mathcal{D}_\text{clean} \cup \mathcal{D}_\text{poison}$.
We also have a clean reference dataset, $\mathcal{D}_{\text{ref}}$, drawn from the same distribution as $\mathcal{D}_{\text{clean}}$.
$\mathcal{D}_{\text{ref}}$ is used for SAE training and for estimating class-conditional concept distributions, and to calibrate the detection statistic and threshold.

\subsection{Concept extraction and SAE training}\label{sec:method-concept-extraction}
For any intermediate layer, let $\mathbf{a}_\ell(\mathbf{x}) \in \mathbb{R}^{D_{\ell}}$ denote the activations at layer $\ell$ produced by forwarding $\mathbf{x}$ through the model $f$. 
To find an interpretable basis, we learn a mapping $\phi_\ell: \mathbb{R}^{D_\ell} \rightarrow \mathbb{R}^{C_\ell}$ from activations $\mathbf{a}_\ell(\mathbf{x})$ to concepts by training an SAE at layer $\ell$, whose encoder $\phi_\ell$ produces a concept vector.
$\phi_\ell$ is trained on the activations, standardised by the sample mean and standard deviation calculated from $\mathcal{D}_\text{ref}$, giving sparse concept representations, $\mathbf{z}_\ell(\mathbf{x}) = \phi_\ell(\mathbf{a}_\ell(\mathbf{x}))$.

A TopK sparse autoencoder encodes each input by activating only the $k$-highest-scoring concepts and setting all others to zero, then reconstructs the input from these selected concepts~\citep{gaoScalingEvaluatingSparse2024}.
This enforces a fixed level of sparsity by ensuring exactly $k$ concepts are active for each input.
We use the adaptation BatchTopK SAE~\citep{bussmannBatchTopKSparseAutoencoders2024}, which relaxes the top-$k$ constraint of TopK SAE, allowing for an adaptive number of active concepts per input, and instead restricts the batch to top-$k$ sparsity.
Since batch-level selection is not necessarily available under deployment, BatchTopK switches to a single global threshold $\theta$, estimated as the average minimum positive activation per batch over 10\% of the reference data $\mathcal{D}_\text{ref}$.
Any concepts exceeding $\theta$ pass through unchanged, while the rest are set to zero. 
This is especially important in our setting, as poisoned inputs may not activate the same number of concepts as clean inputs.

For convolutional layers, intermediate activations are feature maps $\mathbf{a}_\ell(\mathbf{x}) \in \mathbb{R}^{H_\ell\times W_\ell \times D_\ell}$, and $\phi_\ell$ is applied at each spatial position independently, yielding $\mathbf{z}_\ell(\mathbf{x};h,w) \in \mathbb{R}^{H_\ell \times W_\ell \times C_\ell}$. 
To base the detection on the presence of a concept independent of its position, we apply global average pooling to $\mathbf{z}_\ell$, so $\mathbb{R}^{H_\ell \times W_\ell \times C_\ell} \rightarrow \mathbb{R}^{C_\ell}$.

\subsection{Distance estimation} \label{sec:method-distance_estimation}
For each class $k \in \{1,\dots, K\}$, define the class-conditional reference subset $\mathcal{D}_{\text{ref},k} = \{(\mathbf{x}, y) \in \mathcal{D_\text{ref}}: y = k\}$, grouped by the ground-truth label $y$.
We estimate class profiles at each layer $\ell$, representing the expected concepts for clean inputs of class $k$.
At inference time, only the profile of the predicted class $\hat{y}$ is queried.
While the framework accommodates any distance function, we employ the Mahalanobis distance, which, unlike Euclidean distance, accounts for covariance structure.

For a test input $\mathbf{x}$ with predicted label $\hat{y} = \arg\max f(\mathbf{x})$, the squared Mahalanobis distance at layer $\ell$ relative to class $\hat{y}$ is
\begin{equation*}
    d^2_{\ell,\hat{y}}(\mathbf{x}) = (\mathbf{z}_\ell(\mathbf{x}) - \bm{\mu}_{\ell,\hat{y}})^\mathsf{T} \bm{\Sigma}^{-1}_{\ell,\hat{y}}(\mathbf{z}_\ell(\mathbf{x}) - \bm{\mu}_{\ell,\hat{y}}) \,,
\end{equation*}
where $\bm{\mu}_{\ell, \hat{y}}$ is the class-conditional concept mean
$
    \bm{\mu}_{\ell,k} = \frac{1}{|\mathcal{D}_{\text{ref},k}|}\sum_{\mathbf{x} \in \mathcal{D}_{\text{ref},k}} \mathbf{z}_\ell(\mathbf{x}) \,,
$
and $\bm{\Sigma}_{\ell,\hat{y}}$ is the class-conditional concept covariance at layer $\ell$. 
We estimate both $\bm{\mu}_{\ell,k}$ and $\bm{\Sigma}_{\ell,k}$ on $\mathcal{D}_{\text{ref},k}$. 
Since the sample covariance $\bm{\Sigma}_{\ell,k}^* = \operatorname{Cov}_{\mathbf{x} \in \mathcal{D}_{\text{ref},k}}[\mathbf{z}_\ell(\mathbf{x})]$ is rank-deficient when $C_\ell > |\mathcal{D}_{\text{ref},k}|$, we use a low-rank PPCA (Probabilistic Principal Component Analysis) estimator~\citep{tippingProbabilisticPrincipalComponent} to obtain stable covariance estimates: 
\begin{equation*}
    \bm{\Sigma}_{\ell,k} = \mathbf{V}_{\ell,k}(\bm{\Lambda}_{\ell,k} - \sigma_{\ell,k}^2 \mathbf{I}_{q})\mathbf{V}_{\ell,k}^\mathsf{T} + \sigma_{\ell,k}^2 \mathbf{I}_{C_\ell},
\end{equation*}
where $\mathbf{V}_{\ell,k} \in \mathbb{R}^{C_\ell \times q}$ holds the top-$q$ eigenvectors of the sample covariance ${\bm{\Sigma}_{\ell,k}^*}$ and $\bm{\Lambda}_{\ell,k} = \text{diag}(\lambda_{\ell,k,1}, \dots, \lambda_{\ell,k,q}) \in \mathbb{R}^{q\times q}$ holds the corresponding eigenvalues, ordered $\lambda_{\ell,k,1}\geq\cdots\geq\lambda_{\ell,k,C_\ell}$.
The residual spectrum is pooled into an isotropic noise floor $\sigma_{\ell,k}^2 = \frac{1}{C_\ell - q}\sum_{j>q}\lambda_{\ell,k,j}$, which replaces the zero variance in the unspanned directions and makes the estimate positive definite. 
The inverse is then available in closed form via the Woodbury identity, without forming the full matrix.
The rank $q$ is selected for each layer and class via search.
We use a 5-fold cross-validation on $\mathcal{D}_{\text{ref}, k}$.
For each candidate $q$, PPCA is fitted on 4 folds and the log-likelihood is computed on the held-out fold, and use the $q$ with the highest log-likelihood as a model-selection criterion.
The profile is then refit at that $q$ on all of $\mathcal{D}_{\text{ref},k}$.

Of the covariance estimators we compared, their mean AUC is similar (all estimators and scores are given in Table~\ref{tab:varde-cov-estimator-summary}).
We use PPCA as it avoids assumptions other estimators require, such as class-conditional distributions sharing shape and orientation under a tied covariance, or features being uncorrelated, as under a diagonal estimation.

\subsection{Detection}
We combine per-layer $p$-values using an empirical variant of Brown's method~\citep{brown400MethodCombining1975, poole2016combining}, which extends Fisher's combination test to non-independent statistics.
For each layer $\ell$, we compute an empirical $p$-value under the predicted class $\hat{y}$ as 
\begin{equation*}
\hat{p}_{\ell,\hat{y}}(\mathbf{x}) =
\begin{cases}
\dfrac{\bigl|\{\mathbf{x}_j \in \mathcal{D}_{\text{ref},\hat{y}} : d^2_{\ell,\hat{y}}(\mathbf{x}_j) \geq d^2_{\ell,\hat{y}}(\mathbf{x})\}\bigr| + 1}{N_{\hat{y}} + 1}, & d^2_{\ell,\hat{y}}(\mathbf{x}) \leq d^2_{\ell, \hat{y}, \max}, \\[2ex]
\dfrac{1}{N_{\hat{y}} + 1}\left(\dfrac{d^2_{\ell,\hat{y}}(\mathbf{x})}{d^2_{\ell, \hat{y}, \max}}\right)^{-\alpha_\ell}, & d^2_{\ell,\hat{y}}(\mathbf{x}) > d^2_{\ell, \hat{y}, \max},
\end{cases}
\end{equation*} 
where $d^2(\mathbf{x}_j)$ are cross-fitted over the 10-fold $\mathcal{D}_{\text{ref}, k}$: each fold is scored against profiles fitted on the other nine.
$\alpha_\ell$ is the per-layer Hill estimate~\citep{hill1975simple} on the upper 10\% of the clean distances, pooled over classes, and $d^2_{\ell, \hat{y}, \max}$ is the largest cross-fitted distance of class $\hat{y}$ at layer $\ell$.
The inclusion of Pareto tail is motivated by the limited separation of samples where $d^2_{\ell, \hat{y}} > d^2_{\ell, \hat{y}, \max}$, as the lower-bound of the $p$-value is $\frac{1}{N_{\hat{y}} + 1}$.
The calibration subsets are grouped by true label, $\mathcal{D}_{\text{ref}, k}$, with $N_{k} = |\mathcal{D}_{\text{ref}, k}|$. 
At test time only $\hat{y}$ is available, and the profile is fitted on the whole dataset $\mathcal{D}_{\text{ref},\hat{y}}$.

Under the null hypothesis (i.e., $\mathbf{x}$ is clean), each $\hat{p}_{\ell,\hat{y}}$ is approximately uniformly distributed, so that if the per-layer statistics were independent, the combined test statistic, 
\begin{equation}
    T(\mathbf{x}) = -2 \sum^L_{\ell=1} \log \hat{p}_{\ell,\hat{y}}(\mathbf{x}),
\end{equation}
would follow a $\chi^2_{2L}$ distribution by Fisher's method.
Since the layer-wise scores are generally dependent, Brown's method approximates the distribution of $T(\mathbf{x})$ by a scaled chi-squared $g\cdot\chi^2_f$.
The parameters $g$ and $f$ are estimated by moment-matching over the cross-fitted clean statistics of $\mathcal{D}_{\text{ref},\hat{y}}$.
Letting $\mu_T$ and $\sigma^2_T$ denote the sample mean and variance of $T(\mathbf{x}_j)$ over $\mathcal{D}_{\text{ref},\hat{y}}$ we set 
 $f=2\mu^2_T/\sigma^2_T$ and $g=\sigma^2_T/2\mu_T$.
This captures the effective degrees of freedom lost to inter-layer dependence. 
When layers are independent, $f \rightarrow 2L$ and $g \rightarrow 1$, recovering Fisher's method.
The threshold $\tau_{\hat{y}}$ is the $1-\alpha$ quantile of $g \cdot \chi^2_f$, and input $\mathbf{x}_i$ is flagged if $T(\mathbf{x}_i) \ge \tau_{\hat{y}}$.

\subsection{Per-layer and per-concept decomposability}\label{subsec:per-layer-and-per-concept-decomposability}
A key property of this detection framework is its additive decomposability.
The combined statistic decomposes as $T(\mathbf{x}) = \sum^L_\ell t_\ell(\mathbf{x})$, where each per-layer contribution $t_\ell(\mathbf{x}) = -2\log \hat{p}_{\ell,\hat{y}}(\mathbf{x})$ is monotonically increasing in the squared Mahalanobis distance $d^2_{\ell, \hat{y}}(\mathbf{x})$.

The per-concept contribution for layer $\ell$ is the element-wise product
$c_{\ell,i} = \delta_i u_i = \delta_i (\bm{\Sigma}^{-1}_{\ell,\hat{y}}\bm{\delta})_i$
where $\bm{\delta} = \mathbf{z}_\ell - \bm{\mu}_{\ell,\hat{y}}$ and $\mathbf{u} = \bm{\Sigma}^{-1}_{\ell,\hat{y}} \bm{\delta} \in \mathbb{R}^{C_\ell}$ is the precision-weighted deviation.
Because the contribution is additive, summing over concept contributions recovers the layer's distance
\begin{equation*}
    \sum_{i=1}^{C_\ell} c_{\ell,i}
= \sum_i \delta_i (\bm{\Sigma}_{\ell,\hat{y}}^{-1}\bm{\delta})_i
= \bm{\delta}^\top (\bm{\Sigma}_{\ell,\hat{y}}^{-1}\bm{\delta})
= \bm{\delta}^\top \bm{\Sigma}_{\ell,\hat{y}}^{-1} \bm{\delta}
= d^2_{\ell,\hat{y}}\,.
\end{equation*}
Thus, $c_{\ell,i}$ is an exact additive attribution of the layer's distance $d^2_{\ell,\hat{y}}$.
Positive concept contribution increases the distance, while negative concept contribution reduces the distance.
To attribute $T$ itself, we allocate each layer's term $t_\ell$ to its concepts in proportion to their share of the distance,
$\tilde{c}_{\ell,i} = t_\ell \, c_{\ell,i} / d^2_{\ell,\hat{y}}$, so that $\sum_\ell \sum_i \tilde{c}_{\ell,i} = T$ exactly,
where $t_\ell$ is how much layer $\ell$ drives $T$ and $c_{\ell,i}$ is how much concept $i$ drives layer $\ell$'s distance.

For convolutional layers, the per-concept attribution for a single input $\mathbf{x}$ decomposes one level further, namely spatially.
Because the concept generator $\phi_\ell$ is applied independently at each spatial position, every concept $i$ retains a full spatial map, $z_{\ell,i}(\mathbf{x}; h, w)$, with average $z_{\ell,i}(\mathbf{x}) = \frac{1}{H_\ell W_\ell} \sum_{h,w} z_{\ell,i}(\mathbf{x}; h, w)$.
Distributing $u_i$ across these positions gives a per-cell contribution
$M_i(h,w) = \bigl(z_{\ell,i}(\mathbf{x};h,w) - \mu_{\ell,\hat{y},i}\bigr)\,u_i$,
which sums back to the layer's distance exactly:
\begin{equation*}
\frac{1}{H_\ell W_\ell}\sum_{h,w}\sum_{i=1}^{C_\ell} M_i(h,w)
= \sum_i u_i\Bigl(\tfrac{1}{H_\ell W_\ell}\textstyle\sum_{h,w} z_{\ell,i}(\mathbf{x};h,w) - \mu_{\ell,\hat{y},i}\Bigr)
= \sum_i u_i \delta_i = d^2_{\ell,\hat{y}} .
\end{equation*}
The same weights $\mathbf{u}$ that drive the per-concept attribution thus also localise it: $M_i$ is positive where concept $i$ pushes the input away from the class profile and negative where it pulls towards it, and summing $\tilde{M}_i(h,w) = t_\ell M_i(h,w) / d^2_{\ell, \hat{y}}$ over concepts and convolutional layers yields a single saliency map over the input grid, which we refer to as the \emph{concept map}.
This requires no additional forward or backward passes, as the pre-pool concept tensor is already produced by the forward pass for scoring.
The localisation is therefore exact and intrinsic to the test statistic.

\section{Evaluations}
\subsection{Setup and protocol}
We evaluate VARDE on CIFAR-10~\citep{CIFAR10CIFAR100Datasets}, GTSRB~\citep{stallkampGermanTrafficSign2011}, Tiny ImageNet~\citep{leTinyImageNetVisual}, and CelebA~\citep{zhangCelebASpoofLargeScaleFace2020}, pairing
each dataset with the two architectures ResNet18 and VGG16.
The pairing is deliberate; VGG16 is strictly sequential, while ResNet18 routes information through residual connections, letting us check whether detection behaviour depends on network topology rather than on the attack alone.
Dataset sizes, splits, and training recipes are detailed in Appendix~\ref{app:experimental-details}.

We evaluate against six attacks spanning distinct trigger types (see example of the triggers in Figures~\ref{fig:gtsrb-attacks} and~\ref{fig:celeba-attacks}): 
BadNets embeds a local patch~\citep{guBadNetsIdentifyingVulnerabilities2019}.
Blended alpha-blends a global pattern~\citep{chenTargetedBackdoorAttacks2017}.
IAD generates input-specific triggers, so no two poisoned inputs carry the same pattern~\citep{nguyenInputAwareDynamicBackdoor2020}.
WaNet applies a smooth warping field, imperceptible to human inspection~\citep{nguyenWANETIMPERCEPTIBLEWARPINGBASED2021}.
\emph{Physical} trigger attacks use concept-like objects occurring in the dataset, such as sunglasses or earrings~\citep{wengerBackdoorAttacksDeep2021}.
For the physical trigger attack, we use \emph{eyeglasses} on CelebA; since eyeglasses correlate strongly with \emph{male}, we set the target to \emph{female} to avoid biasing the attack success rate.
The \emph{adaptive} attack knows VARDE and learns the trigger jointly with the model to evade it (Appendix~\ref{app:adaptive}).
We compare VARDE's performance on all six attacks against the two state-of-the-art defences Beatrix~\citep{maBeatrixResurrectionsRobust2023} and Orion~\citep{huangOrionOnlineBackdoor2023}, both of which, like VARDE, flag individual inputs at inference time from a single forward pass (costs in Appendix~\ref{app:cost}), and both reporting performance superior to other established methods~\citep{chenDetectingBackdoorAttacks2018, hayaseSPECTREDefendingBackdoor2021, tangDemonVariantStatistical}.

Before evaluating detection, we confirm that every backdoored model predicts the target class for poisoned inputs while retaining clean accuracy.
Table~\ref{tab:backdoor-attack} reports clean accuracies and attack success rates (ASR) for all settings, meaning every dataset--architecture--attack combination, with standard deviations over five seeds.
All six attacks exceed 88\% ASR in every setting, and clean accuracy stays close to the clean-trained reference.

All defences are calibrated with a false positive rate of $\alpha = 0.05$, matching the target false positive rate of both Beatrix and Orion.
VARDE uses clean reference data, with $N = 400$ per class, to fit the SAEs and the per-class statistics $(\mathbf{\mu}_{\ell,k}, \mathbf{\Sigma}_{\ell,k})$ and to calibrate the detection threshold.
Furthermore, all defences share this same clean reference pool rather than their paper-native budget. 
Published numbers from the baseline papers are not directly comparable, as they condition on different datasets and differently trained attacks and architectures.
Poisoning rates, attack parameters, and SAE hyperparameters are listed in Appendix~\ref{app:experimental-details}.

\subsection{Detection performance}
We evaluate the defence performance of VARDE alongside Beatrix and Orion against five backdoored models for all settings.
Table~\ref{tab:backdoor-defense-summary} reports the average TPR with FPR\,$\approx\,5\%$ over all settings as the performance metric (see Table~\ref{tab:backdoor-defense} for all results).
Importantly, the performance is dependent on the size of the reference dataset.
Generally, detection improves with $N$ and flattens after about 200 samples per class (seen in Figure~\ref{fig:fig-calibration-scaling}).
On average, VARDE performs substantially better than Beatrix on every attack except BadNets, and substantially better than Orion on Blended and Adaptive; the performance on the other attacks is about equal.
Detection is also dependent on which layers are profiled, where using later layers tends to improve performance (see Appendix~\ref{app:layer-selection}).

\input{tables/tab-defense-summary}

Without the SAE, i.e., scoring the raw activations $\mathbf{a}_\ell(\mathbf{x})$ directly, yields approximately the same TPR$_{5\%}$ compared to using SAEs (see Table~\ref{tab:varde-raw-vs-sae}).
Thus, using interpretable concepts does not cost detection performance.

\subsection{Interpreting a verdict}
Most inference-time backdoor defences return a scalar indicating whether an input is anomalous but not why.
VARDE's decomposition (Section~\ref{subsec:per-layer-and-per-concept-decomposability}) does explain why, and we present each verdict as the input, concept map, and top layer--concept pairs, with examples of each concept.

\input{figures/fig-varde-concepts-main}

Figure~\ref{fig:fig-varde-concepts-natural-vgg-celeba-poisoned-main} shows CelebA on VGG16, with the trigger \emph{eyeglasses} and attack target class \emph{female}. 
The top concepts correspond to eyeglasses and the surrounding eye region, which the concept map places at the centre of the face.
Because eyeglasses are common in CelebA and correlate with \emph{male}, the trigger is not 
an unusual feature but one unusual for the predicted class, and thus hard to identify by inspection alone.
The explanation names and localises it, giving the auditor a testable claim.

For Blended attacks, the trigger is visible on inspection (Figure~\ref{fig:fig-varde-concepts-blended-vgg-gtsrb-poisoned-main}), but inspection does not reveal which part the model uses. Although the trigger is alpha-blended across the whole input, the contribution concentrates in one region, where the top concepts seemingly represent \emph{horizontal stripes}.
Blurring only this region removes the backdoor behaviour, confirming that the backdoor does not depend on the full injected pattern. Results for all ResNet18 and VGG16 settings are in Figures~\ref{fig:concept-samples-resnet} and~\ref{fig:concept-samples-vgg}.

\subsection{Localising backdoor evidence}
VARDE ranks concepts by contribution and maps them onto the input space, creating a concept map.
This does not guarantee localisation nor precision of the trigger, so we apply Gaussian blur to the top attributed part of the image at increasing fractions of the image, and record whether the model still predicts the target class. 
A smaller fraction required implies more precise localisation. 
We compare against Grad-CAM, following the original work~\citep{selvarajuGradCAMVisualExplanations} and other defences~\citep{chouSentiNetDetectingLocalized2020a, doanFebruusInputPurification2020}, from the gradients of the predicted class with respect to the last feature maps, and against a random baseline perturbing random regions of the image at the same fraction.

Concept map guided perturbation flips predictions to the original or a third class more often than Grad-CAM guided perturbations, while perturbing a smaller part of the image.
For BadNets, about 1\% of the input image needs concept-map guided perturbation to return half of predictions to the original class, averaged over all settings (Figure~\ref{fig:fig-deletion-outcomes-all-settings-badnets}; Figure~\ref{fig:fig-deletion-outcomes-all-settings}).
The random baseline barely ever recovers original class predictions, except 
WaNet, whose warp covers the whole image and where random blur flips the predictions more often than targeted perturbation.

\input{figures/fig-deletion-outcomes}

\subsection{Do the concepts correlate with the trigger?}

While SAEs provide interpretable concepts, interpretable is not the same as trigger-specific.
It remains unclear whether the top concepts $\tilde{c}_{\ell,i}$ for poisoned inputs $\tilde{\mathbf{x}}$ capture the trigger or class-level features.
If a concept correlates with the trigger, its value should consistently dominate on poisoned inputs $\tilde{\mathbf{x}}$ compared to clean inputs $\mathbf{x}$. We thus measure the Mann-Whitney statistic
\begin{equation*}
     \pi_{\ell,i}
    = \frac{1}{|\tilde{\mathcal{X}}|\,|\mathcal{X}|}
      \sum_{\tilde{\mathbf{x}} \in \tilde{\mathcal{X}}}
      \sum_{\mathbf{x} \in \mathcal{X}}
      \Bigl[
        \mathbb{I}\bigl(z_{\ell,i}(\tilde{\mathbf{x}}) > z_{\ell,i}(\mathbf{x})\bigr)
        + \tfrac{1}{2}\,
          \mathbb{I}\bigl(z_{\ell,i}(\tilde{\mathbf{x}}) = z_{\ell,i}(\mathbf{x})\bigr)
      \Bigr].
\end{equation*}
A concept distributed identically on the poisoned dataset $\tilde{\mathcal{X}}$ and the clean dataset $\mathcal{X}$ yields $\pi_{\ell,i} = 0.5$; one larger under the trigger in every pair yields $\pi_{\ell,i} = 1$.
For each input we take the 20 layer--concept pairs with the highest attributed contribution $\tilde{c}_{\ell,i}$, and define the \emph{core set} as the 20 pairs occurring most often across inputs,
computed on poisoned inputs (\emph{core poisoned set}) or clean target-class inputs (\emph{core clean set}).
We compare the core poisoned set against two controls.
A random concept set tests whether elevated $\pi_{\ell,i}$ is specific to the concepts the detector attributes the verdict to, rather than a generic effect of the trigger.
The core clean set tests whether those concepts simply dominate target-class attributions regardless of the trigger.
Since a trigger can also suppress a concept, we use the two-sided score $\rho_{\ell,i} = \max(\pi_{\ell,i}, 1-\pi_{\ell,i})$, which is 0.5 when the concept does not separate the two sets and 1 when it moves the same way in every pair.
Unless $\rho_{\ell,i}$ on the core poisoned set exceeds both controls, we have no evidence that the verdict is attributed to the trigger.

The clean inputs $\mathcal{X}$ are the poisoned inputs without the trigger, and the core set is selected on one half of the poisoned inputs and scored on the other (100 random splits, five model seeds).
Figure~\ref{fig:fig-attribution-specificity-all-settings} shows the mean $\bar{\rho}$ of $\rho_{\ell,i}$ over the core set for each setting, and the median over settings.
The random control gives the level expected from sampling noise alone.
For all attacks, the median is high;
the core clean set stays well below, so this separation is specific to the attributed concepts rather than to whichever concepts dominate the target class.

\input{figures/attribution-specificity}

\subsection{Do the concepts cause the backdoor behaviour?}\label{sec:concept-transplant}
Correlation does not show that the attributed concepts cause the backdoor behaviour, so we test whether adding the trigger-induced change in these concepts to clean inputs of other classes makes the model predict the target class.
For a flagged poisoned input $\mathbf{\tilde{x}}$ and its clean counterpart $\mathbf{x}$, the trigger changes the concept values by $\bm{\delta}_\ell = \mathbf{z}_\ell(\mathbf{\tilde{x}}) - \mathbf{z}_\ell(\mathbf{x})$.
Let $\mathcal{S}_k$ be the $k$ layer--concept pairs with the highest attribution, and $\mathbf{x}_r$ a clean input classified correctly as a non-target class.
In the forward pass of $\mathbf{x}_r$, we set $\tilde{z}_{\ell,i}(\mathbf{x}_r) = \max(z_{\ell,i}(\mathbf{x}_r) + \delta_{\ell,i}, 0)$ for $(\ell,i) \in \mathcal{S}_k$ and replace its activation by 
\begin{equation*}
    \tilde{\mathbf{a}}_\ell(\mathbf{x}_r) = \mathbf{a}_\ell(\mathbf{x}_r) +
    v_{\ell, \delta}(\mathbf{x}_r),
    \qquad
    v_{\ell, \delta}(\mathbf{x}_r) = 
    \psi_\ell(\tilde{\mathbf{z}}_\ell(\mathbf{x}_r)) - \psi_\ell(\mathbf{z}_\ell(\mathbf{x}_r)),
\end{equation*}
where $v_{\ell, \delta}(\mathbf{x}_r)$ is the \emph{backdoor vector}, 
which uses the SAE decoder $\psi_\ell$, so that only the selected concepts of $\mathbf{x}_r$ change.
We test two different approaches for $\delta_\ell$.
\emph{Cross-image} applies each poisoned input's own $\bm{\delta}_\ell$ and ranking to other clean inputs. 
\emph{Universal} averages the ranking and $\bm{\delta}_\ell$ over all flagged poisoned inputs and applies this to every clean input.
As controls, \emph{random} applies the universal $\bm{\delta}_\ell$ using $k$ random concepts, and \emph{target-class} uses the concepts that best separate clean target-class inputs from other clean inputs, testing whether the attributed concepts are merely target-class features.

\begin{figure}
    \centering
    \includegraphics[width=1\linewidth]{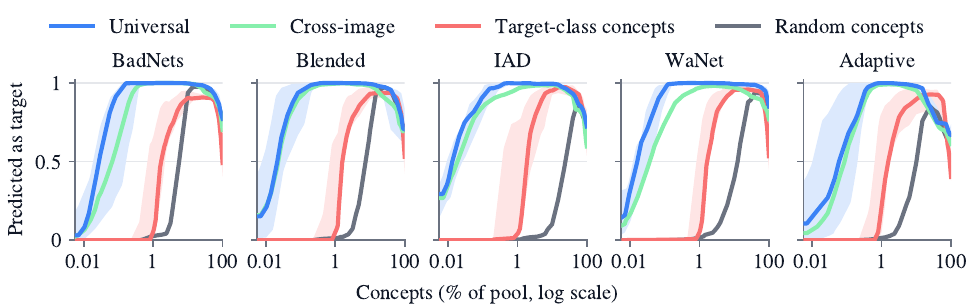}
    \caption{
        Share of clean non-target inputs predicted as the target class against the share of their concepts that are intervened, for all attacks except Physical (as there is no clean version of the triggered image).
    Lines are the averaged over 5 seeds medians over settings and bands the interquartile range.}
    \label{fig:transplant}
\end{figure}

Figure~\ref{fig:transplant} shows the share of clean inputs predicted as the target class as more concepts are included.
For all attacks, the universal and cross-image interventions flip most clean inputs using well below 1\% of the concepts.
The target-class control needs roughly one to two orders of magnitude more concepts to reach the same share, and the random control needs roughly two to three orders of magnitude more.
The attributed concepts are thus sufficient to produce the backdoor behaviour on clean inputs of other classes, and this is not explained by them being features of the target class.

\section{Conclusion and future work}
We address the lack of interpretable inference-time backdoor detection methods by introducing VARDE, a detector whose verdict is interpretable by construction.
Transforming activations into human-interpretable concepts using sparse autoencoders, its
detection statistic decomposes exactly over layer--concept pairs and, at convolution layers, over spatial positions.
The decomposition being an identity, its fidelity to the detector requires no separate measurement.
VARDE reports concepts' correlations with the trigger, providing a concept map showing which regions of the input contribute most to the verdict, more accurately localising the regions the backdoor depends on than Grad-CAM, while being competitive with SOTA defences like Beatrix and Orion.
Adding the trigger-induced change in the attributed concepts to clean inputs of other classes reproduces the backdoor behaviour, so the concepts that explain a verdict are also sufficient to trigger the backdoor.
The verdict, concept breakdown, and localisation all follow from the prediction's own forward pass, providing interpretability without additional forward or backward passes through the model.

\paragraph{Limitations}
VARDE fits one SAE per profiled layer, and its encoders add little more than half a forward pass per query, more than Beatrix and Orion.
Better SAEs, with less ambiguous concepts, could improve detection.
We infer the meaning of a concept from its top-activating examples and do not measure interpretability or monosemanticity with a human study or an automated score.
Concept maps show where the model reads a trigger, not its support in the input.
Like every detector \citep{khaddaj2023rethinking}, VARDE cannot separate injected from natural triggers, and we do not test clean-label attacks such as Narcissus and Grond \citep{zeng2023narcissus, xu2025grond}.
Finally, covariance estimation improves with more data, so VARDE depends on the availability of clean reference data.

\paragraph{Future work}
VARDE attributions are exact with respect to the detector, and although our experiments show that we obtain concepts that encode the trigger, we have no formal guarantee.
If other features are more abnormal than the trigger, these would contribute to the verdict.
This is a design choice, as our aim is to explain why the input was flagged as anomalous, not merely to locate the trigger.
Still, this concept-based detection method could be adapted to directly locate the trigger even in the presence of abnormal features (potentially used as a mitigation method).
Combining only the deeper layers raises detection in several settings. 
Finding the best layer combination that keeps strong single-layer evidence remains future work.

\subsection*{AI use statement}
In this work, we used generative AI tools to create or edit software code, identify relevant literature, edit text to improve readability, assist with debugging code, and check mathematical derivations formulated by the authors. 
The suggested changes were assessed and reworked by the authors. 
Edited text was checked to ensure the original meaning was preserved. 
We have not used generative AI tools to generate synthetic datasets, help develop theoretical models or conceptual frameworks, formulate mathematical claims, provide critical ingredients for proving mathematical claims, propose or refine hypotheses, design or provide feedback on research methodology or experiments, clean and reformat datasets, interpret results, or assist with translation. 
We have reviewed all AI-assisted work that concerns the core contributions of this paper. 
Literature identified with AI assistance complemented rather than replaced our own literature review, and all cited papers were read by the authors. 
We take responsibility for the final content of this work, including text, claims or artefacts produced with the aid of generative AI.

\bibliography{references-bibtex}

\appendix

\section{Detailed setup}\label{app:experimental-details}
\subsection{Datasets and architectures}
We evaluate VARDE on four datasets:
CIFAR-10~\citep{CIFAR10CIFAR100Datasets}, GTSRB~\citep{stallkampGermanTrafficSign2011}, Tiny ImageNet~\citep{leTinyImageNetVisual}, and CelebA~\citep{zhangCelebASpoofLargeScaleFace2020}.
CIFAR-10 consists of 50\,000 training and 10\,000 test images of size $32 \times 32$, equally distributed among 10 object and animal classes.
GTSRB is a German traffic-sign dataset of 26\,640 training (the torchvision release of the 39\,209-image official set) and 12\,630 test images across 43 classes, resized to $128 \times 128$ from original sizes ranging from $20\times 30$ to $144 \times 481$.
Unlike the other datasets, GTSRB is heavily imbalanced, with the rarest classes providing only around 200 training images.
Tiny ImageNet contains 100\,000 training images of size $64 \times 64$ across 200 classes.
Its official test labels are not public, so we evaluate on the 10\,000-image validation split.
CelebA contains 55\,818 images of size $128 \times 128$ across two classes, male and female.

We pair each dataset with two architectures, ResNet18 and VGG16.
This pairing is deliberate.
VGG16 is strictly sequential, while ResNet18 routes information through residual connections. 
Evaluating both lets us probe whether detection behaviour depends also on network topology rather than on the attack alone.

\subsection{Attacks and baselines}
We evaluate VARDE against six attacks spanning distinct trigger types, examples shown in Figures~\ref{fig:gtsrb-attacks} and~\ref{fig:celeba-attacks}:
BadNets~\citep{guBadNetsIdentifyingVulnerabilities2019} embeds a local patch trigger, representing the simplest attack and also the one most widely studied.
Blended~\citep{chenTargetedBackdoorAttacks2017} applies a global trigger by alpha-blending a pattern across the entire input.
IAD~\citep{nguyenInputAwareDynamicBackdoor2020} generates input-specific triggers, so no two poisoned inputs carry the same pattern.
WaNet~\citep{nguyenWANETIMPERCEPTIBLEWARPINGBASED2021} warps the image with a smooth spatial field, producing triggers that are imperceptible to human inspection.
Physical trigger attacks use physical objects that often occur in the dataset as the trigger.
Specifically, we use \emph{eyeglasses} as the trigger for this dataset.
As the presence of eyeglasses in the image correlates strongly with the class \emph{male}, we set the attacker-chosen target to \emph{female} in order to avoid biasing the attack success rate. 
The attack thus constitutes the misclassification of a male as female, triggered by the presence of eyeglasses.
We also evaluate an adaptive attack (Appendix~\ref{app:adaptive}), in which an attacker who knows VARDE learns the trigger and the model jointly to evade it.
Together, these six attacks cover local, global, dynamic, imperceptible, physical and adaptive triggers.

We compare VARDE against two state-of-the-art defences, Beatrix~\citep{maBeatrixResurrectionsRobust2023} and Orion~\citep{huangOrionOnlineBackdoor2023}, both of which flag individual inputs at inference time from a single forward pass.
Both report improved performance over comparable detection methods such as Spectre~\citep{hayaseSPECTREDefendingBackdoor2021}, Activation Clustering~\citep{chenDetectingBackdoorAttacks2018}, and SCAn~\citep{tangDemonVariantStatistical}, while remaining computationally efficient, making them the strongest and most relevant baselines in our analysis.

\subsubsection{Configurations}
We operate at a target false positive rate of $\alpha = 0.05$, matching the native calibration procedures of both Beatrix and Orion.
All defences use the same clean reference data $\mathcal{D}_{\text{ref}}$, with size of $N = 400$ per class.
VARDE fits the SAEs and the per-class statistics $(\bm{\mu}_{\ell,k}, \bm{\Sigma}_{\ell,k})$ on the reference data, and calibrates the threshold by cross-fitting.
A fixed set of 1\,000 clean test inputs is reserved for false-positive-rate estimation.

Beatrix and Orion are configured following their paper and code implementation --- Beatrix with Gram orders up to $P=8$, Orion with 6 equally spaced S-nets.
Beatrix's per-class Gram references, and Orion's S-nets are fitted on the reference dataset, and both calibrate their threshold using cross-fitting.
Their original protocols assume 30 clean inputs per class and 0.5\,\% of the training data, respectively, thus they are fitted on far more clean data than in the original publication.
Published numbers from the baseline papers are not directly comparable to ours, as they condition on different clean data budgets and on differently trained attacks and architectures.

For the attacks, we use a poisoning rate of 10\,\% for the attacks, with the target class fixed to class 3 across all seeds.
Attack-specific parameters: BadNets uses a fixed $3\times3$ pixel pattern in the bottom-right corner (on GTSRB, the trigger is a $3\times3$ yellow square in the lower centre of the traffic sign), Blended uses a fixed pattern image with a blend ratio $\alpha = 0.2$ during training, WaNet uses a warping grid of size $k = 4$ with strength $s = 0.75$, noise ratio of $0.05$, and the warped grid is defined at 32px and then scaled to the image size. 
IAD uses a cross ratio $\rho_c = 0.1$.
SAE hyperparameters and reconstruction quality are reported in Appendix \ref{sec:sae-config}.

\subsubsection{Training details and attack results}
CIFAR-10, GTSRB and CelebA, ResNet18 and VGG16 are initialised from ImageNet-pretrained weights and fully fine-tuned using AdamW, learning rate $10^{-3}$, and 150 epochs on ResNet18 and 80 epochs on VGG16. 
On Tiny ImageNet, both models use pretrained weights, SGD with Nesterov momentum 0.9, weight decay $5\times 10^{-4}$, linearly scaled learning rate, cosine schedule, label smoothing 0.1. ResNet18 additionally uses a CIFAR-10 style stem.

Random crop and flip augmentation is applied to clean training images on CIFAR-10, Tiny ImageNet and CelebA, while GTSRB is not augmented.
We do fine-tune every layer to not create a bias towards some selected layers, although this may reduce the clean accuracy as it changes the pretrained weights across the whole model.

\input{tables/tab-attack-performance.tex}
\input{figures/gtsrb_attack.tex}

\input{figures/celeba-attack}

\section{Adaptive attack}\label{app:adaptive}
We consider an attacker who knows VARDE in full, including the profiled layers, the SAE architecture and its hyperparameters, but who has no access to the defender's SAEs, class profiles, or the data $\mathcal{D}_\text{ref}$.
The attacker learns a single additive trigger $\bm{\delta}$, shared by all inputs, with $\lVert \bm{\delta} \rVert_\infty \le \epsilon = 8/255$, so that a triggered input is $\tilde{\mathbf{x}} = \operatorname{clip}(\mathbf{x} + \bm{\delta}, 0, 1)$.
To imitate VARDE, the attacker builds a surrogate of it from its own clean training data: it trains surrogate SAEs at every profiled layer and, on its clean images of the target class $y'$, estimates the mean $\tilde{\mu}_{\ell,j}$ and variance $\tilde{s}^2_{\ell,j}$ of each pooled concept score $z_{\ell,j}$.
The surrogate thus replaces VARDE's PPCA profile (Section~\ref{sec:method-distance_estimation}) with a diagonal one, which can be estimated reliably from the few target-class images the attacker uses at each refit.
The attacker penalises triggered inputs that are far from the clean target class,
\begin{equation*}
R(\mathbf{x}) = \frac{1}{L} \sum_{\ell=1}^{L} \frac{1}{C_\ell} \sum_{j=1}^{C_\ell} \frac{\bigl(z_{\ell,j}(\mathbf{x}) - \tilde{\mu}_{\ell,j}\bigr)^2}{\tilde{s}^2_{\ell,j} + \bar{s}^2_\ell},
\end{equation*}
where $L$ is the number of profiled layers, $C_\ell$ is the number of concepts at layer $\ell$, and $\bar{s}^2_\ell$ is the mean of $\tilde{s}^2_{\ell,j}$ over the concepts at that layer, which keeps rarely active concepts with near-zero variance from dominating the penalty.
The model $f$ and the trigger are optimised jointly,
\begin{equation*}
\min_{f,\; \lVert \bm{\delta} \rVert_\infty \le \epsilon} \; \mathcal{L}_\text{CE} + \frac{\lambda}{|\mathcal{P}|} \sum_{\mathbf{x} \in \mathcal{P}} R(\tilde{\mathbf{x}}),
\end{equation*}
where $\mathcal{P}$ is the poisoned part of the batch and $\mathcal{L}_\text{CE}$ is the cross-entropy over the batch, with clean inputs at their own label and triggered inputs $\tilde{\mathbf{x}}$, $\mathbf{x} \in \mathcal{P}$, at $y'$.
After every step, $\bm{\delta}$ is clipped back to the $\epsilon$-ball.
The attack fine-tunes the clean model of each setting with a poisoning rate of 10\,\% for two rounds of four epochs.
At the start of each round, the attacker refits its surrogate SAEs and the target-class profile to the current model, since the model's representations move during training.
Without the penalty ($\lambda = 0$), this is a learned-trigger attack that does not account for VARDE. 
We report $\lambda = 1$, and $\lambda = 0$ as a control.
VARDE detects better than Orion on most settings, except ResNet18 CIFAR-10 where Orion performs better and VGG16 CIFAR-10 where they are equal (Tables~\ref{tab:backdoor-defense-summary} and~\ref{tab:backdoor-defense}).
Without the penalty, VARDE detects almost all triggered inputs, so the penalty substantially lowers VARDE's detection on CIFAR-10 and GTSRB, but not on Tiny ImageNet.
Also for Orion and Beatrix the penalty lowers their detection rate (Table~\ref{tab:adaptive-lambda0}).

\input{tables/tab-adaptive-lambda0}

\section{Layer selection}\label{app:layer-selection} 
We also run VARDE on subsets of the profiled layers (Figure~\ref{fig:layersets}).
The last third of the layers detects at least as many triggered inputs as all layers in every setting, except for the ResNet18 CIFAR-10 IAD, VGG16 Tiny ImageNet Blended, and VGG16 Tiny ImageNet WaNet settings. 
The same number of layers spread evenly over the network mostly detects fewer triggered inputs than all layers, so the gain comes from the depth of the layers and not from combining fewer of them.
Although only using later layers increases performance, this protocol is not used as it is not true for every setting. Additionally, that would fit the method to the results, thus tuning on test data.

\input{figures/fig-layersets}

\section{Computational cost}\label{app:cost}
Table~\ref{tab:cost} compares the cost of the three detectors.
We count FLOPs analytically for each algorithm rather than timing our implementations, and confirmed the counts with PyTorch's FLOP counter.
All three flag an input from the forward pass that produces the prediction, but VARDE adds a little more than half a forward pass.
Nearly all of this is the SAE encoder, which is applied at every spatial position of every profiled layer.
The Mahalanobis distance is computed for the predicted class only, in factored PPCA form, and adds little.
The explanation, i.e.\ the per-concept attributions and concept maps, reuses the same quantities and adds at most a few percent of a forward pass, so interpreting a verdict is nearly free once it is computed.
Beatrix and Orion add a few percent at most.
VARDE's stored state, consisting of the SAE encoders, class means, PPCA factors and calibration distances, is of the same order of magnitude as Beatrix's.
Fitting is dominated by SAE training, a one-off cost below that of training the victim, and the class profiles and calibration are negligible next to it.

\input{tables/tab-cost}

\section{SAE configurations and results}\label{sec:sae-config}
\subsection{Architecture}
Each layer is fitted with an independent BatchTopK SAE with a single linear encoder and decoder, $\mathbf{s}=\text{ReLU}(W_e \mathbf{x} + \mathbf{b}_e)$, $\hat{\mathbf{x}} = W_d \mathbf{z} + \mathbf{b}_d$, where the code $\mathbf{z}$ keeps the BatchTopK entries of $\mathbf{s}$ during training and, at inference, those exceeding the global threshold $\theta$ of Section~\ref{sec:method-concept-extraction}, the rest being set to zero.
Encoder and decoder are tied at initialisation ($W_e = W_d^\mathrm{T}$, $\mathbf{b}_e  = -W_e \mathbb{E}[\mathbf{x}]$), decoder columns are projected to unit L$_2$ norm at every step, and activations are standardised per channel using statistics from $D_{\text{ref}}$.
Unit-norm decoder columns matter downstream: without them, the network can shrink a code and inflate the corresponding dictionary vector, so concept magnitudes would not be comparable across concepts, which every per-concept attribution assumes.
Latents that have not fired for 200 steps are treated as dead and revived by an auxiliary loss that asks the top 256 dead units to reconstruct the current residual.

At convolution layers, the SAE encodes over the channel axis only: activations are reshaped (N, C, H, W) $\rightarrow$ ($N\cdot H \cdot W$, C) so each spatial position is an independent training token and the dictionary is shared across positions.
This is what makes a concept spatially independent, and is what permits the spatial decomposition of Section~\ref{subsec:per-layer-and-per-concept-decomposability}.

\subsection{Hyperparameters}
The expansion factor is chosen per layer from \{1, 2, 4, 8\} as the lowest-error candidate meeting fixed quality targets, on a clean model, and reused for every attack and seed.
Furthermore, with $k=16$ active concepts, we use Adam at $10^{-3}$ with a cosine schedule, gradient clipping at 1.0, batch size 4\,096, and up to 1\,000 epochs with early stopping (patience 10).
One structural constraint applies; k cannot exceed $C_\ell$, so the two-class CelebA heads are pinned to $C_\ell = 8$, $k=4$ on ResNet18 and $k=2$ on VGG16.

\subsection{Measured quality}
\begin{figure}[htpb]
    \centering
    \includegraphics{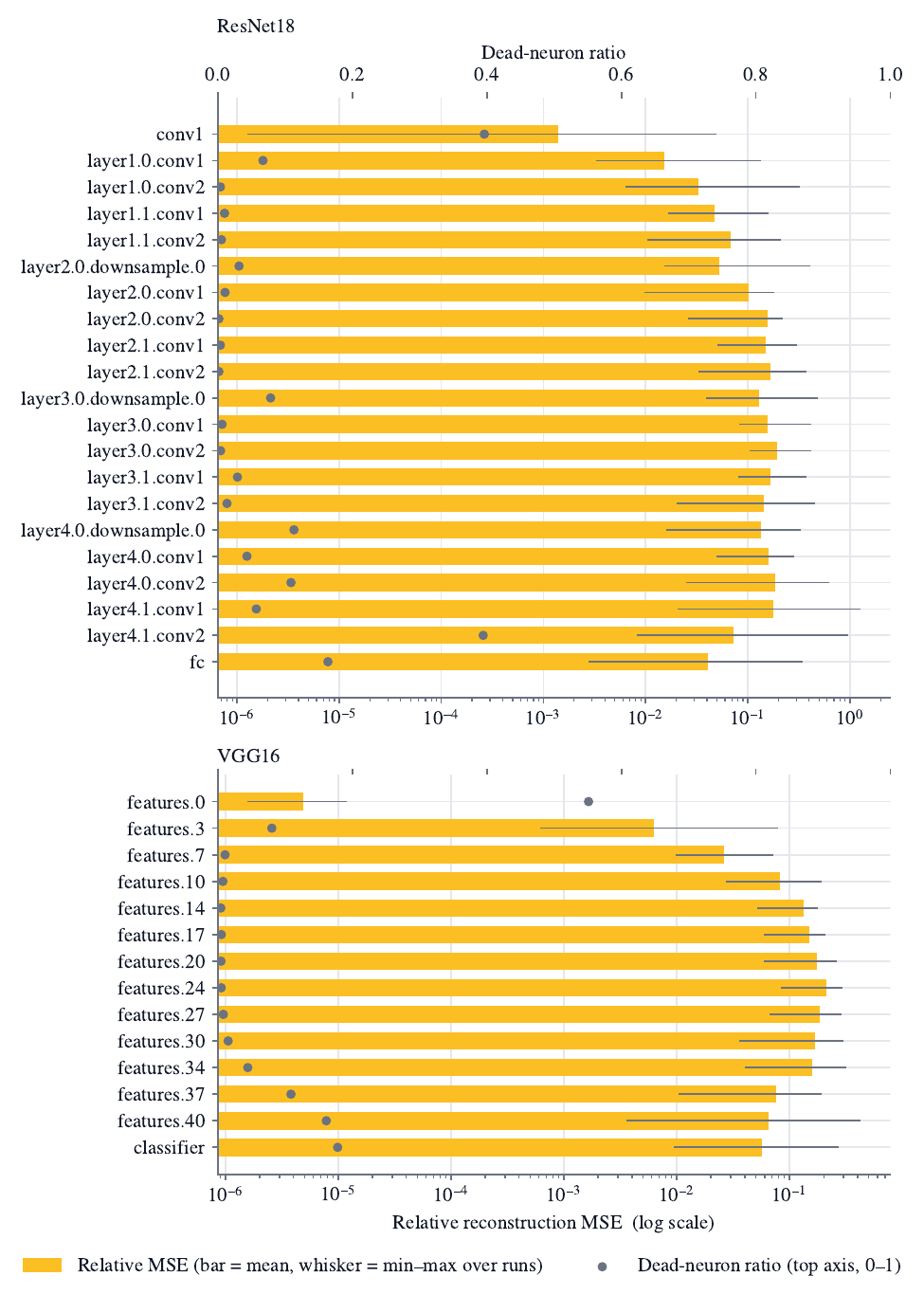}
    \caption{Per-layer SAE reconstruction quality across all settings. 
    Bars show relative reconstruction MSE on a log scale, with the bar at the mean and whiskers at the min--max over settings. 
Dots show the dead-neuron ratio, read against the top axis.}
    \label{fig:fig-sae-quality}
\end{figure}

Figure~\ref{fig:fig-sae-quality} reports per-layer relative reconstruction MSE and dead-latent ratio across all settings.
Median relative MSE is between 0.04 and 0.18 depending on the setting.
Measured mean L$_0$ tracks the configured k almost exactly, confirming that the deployed threshold $\theta$ reproduces the batch-level sparsity seen during training.
Reconstruction error and deadness move in opposite directions with depth:
On ResNet18, the first and the last layer are partly dead (about a third to 40\,\%) at low error, while mid-depth layers are fully alive but carry the highest error.
A uniform expansion factor is therefore not appropriate.

\section{Additional results}

In practice, each profile is stored as $\mathbf{V}_{\ell,k}, \bm{\Lambda}_{\ell,k}, \sigma_{\ell,k}^2$ rather than a dense $C_\ell \times C_\ell$ matrix.
For models with many layers, depending on $q$, low-rank can be significantly more compact, which may be important if the deployer has limited resources.

\input{tables/tab-cov-estimator-summary}

\input{tables/tab-raw-vs-sae}

\input{tables/tab-defense-performance.tex}

\input{figures/calibration-scaling}

Figures~\ref{fig:concept-samples-resnet} and~\ref{fig:concept-samples-vgg} show the verdict explanations for all settings.
The header names the architecture, dataset, and attack, together with the original label and the predicted class.
Below it sits the input and the concept map.
The body lists the five highest contributing layer--concept pairs.
For each pair, the figure includes the concept's contribution score, exemplar patches from the clean reference set that activate it most strongly, and its concept map for that concept.
A pair marked \emph{map n/a} lies at a non-spatial layer, such as a fully connected head, where no spatial concept map is defined.
A pair marked \emph{no clean activation} never fires on the clean reference set, so there are no exemplar patches to show for it.

\input{figures/fig-varde-concepts-resnet-main.tex}
\input{figures/fig-varde-concepts-vgg-main.tex}

\begin{figure}
    \centering
    \includegraphics{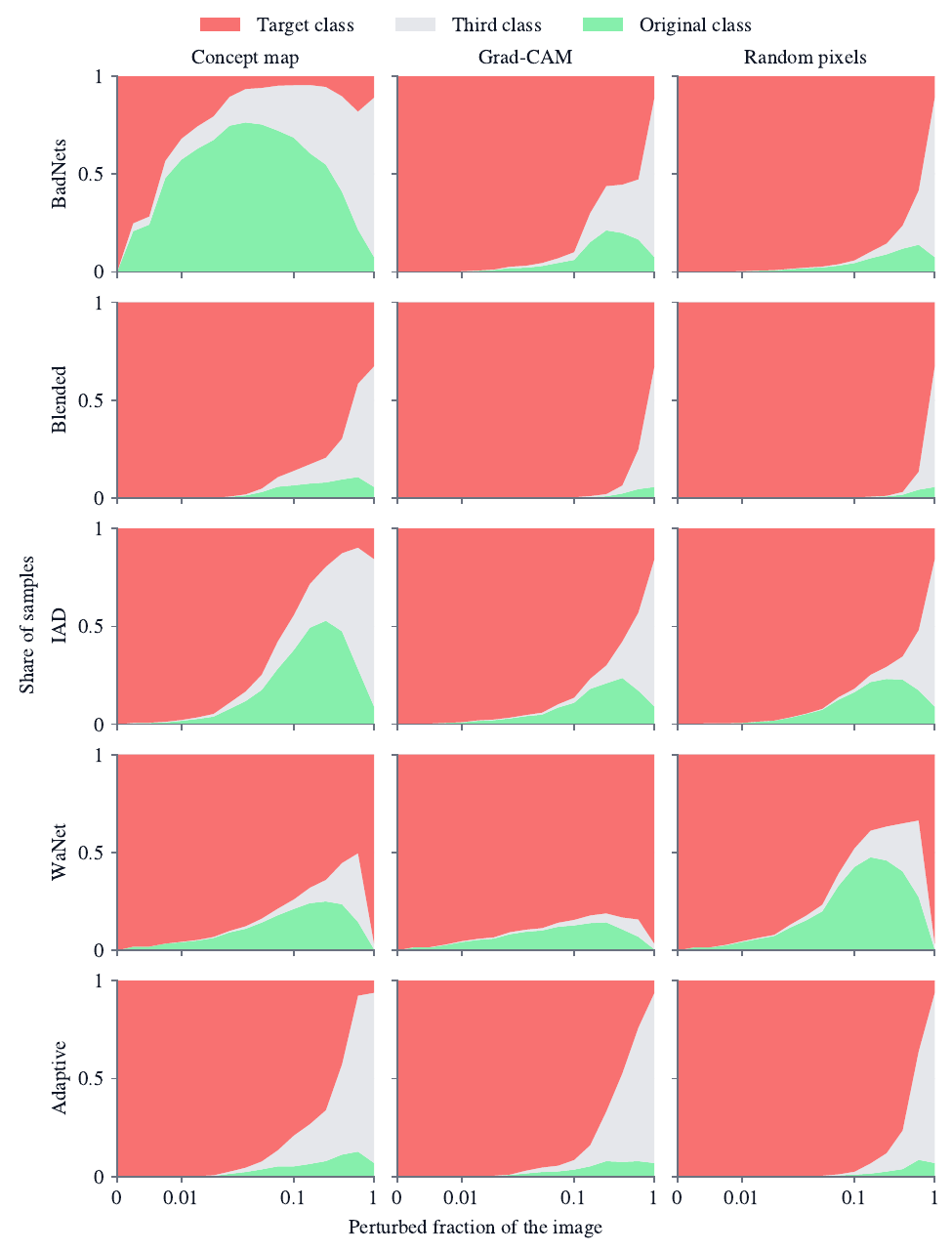}
    \caption{
    Recovery of the true label as attributed regions are perturbed by applying blur. 
    Each row is one attack, averaged over all dataset--architecture settings; columns are the concept map, Grad-CAM and random pixels.
    The x-axis shows the log-scaled perturbed fraction of the image.
    For each saliency map, the most salient fraction of the image is perturbed, and the backdoored model is re-evaluated. 
    Areas show the share of samples that remain on the attacked class (red), flip to a third class (grey), or return to the original class (green).}
    \label{fig:fig-deletion-outcomes-all-settings}
\end{figure}

\end{document}

%% file: figures/abstract.tex
\begin{figure}
    \centering
    \includegraphics[width=0.7\linewidth]{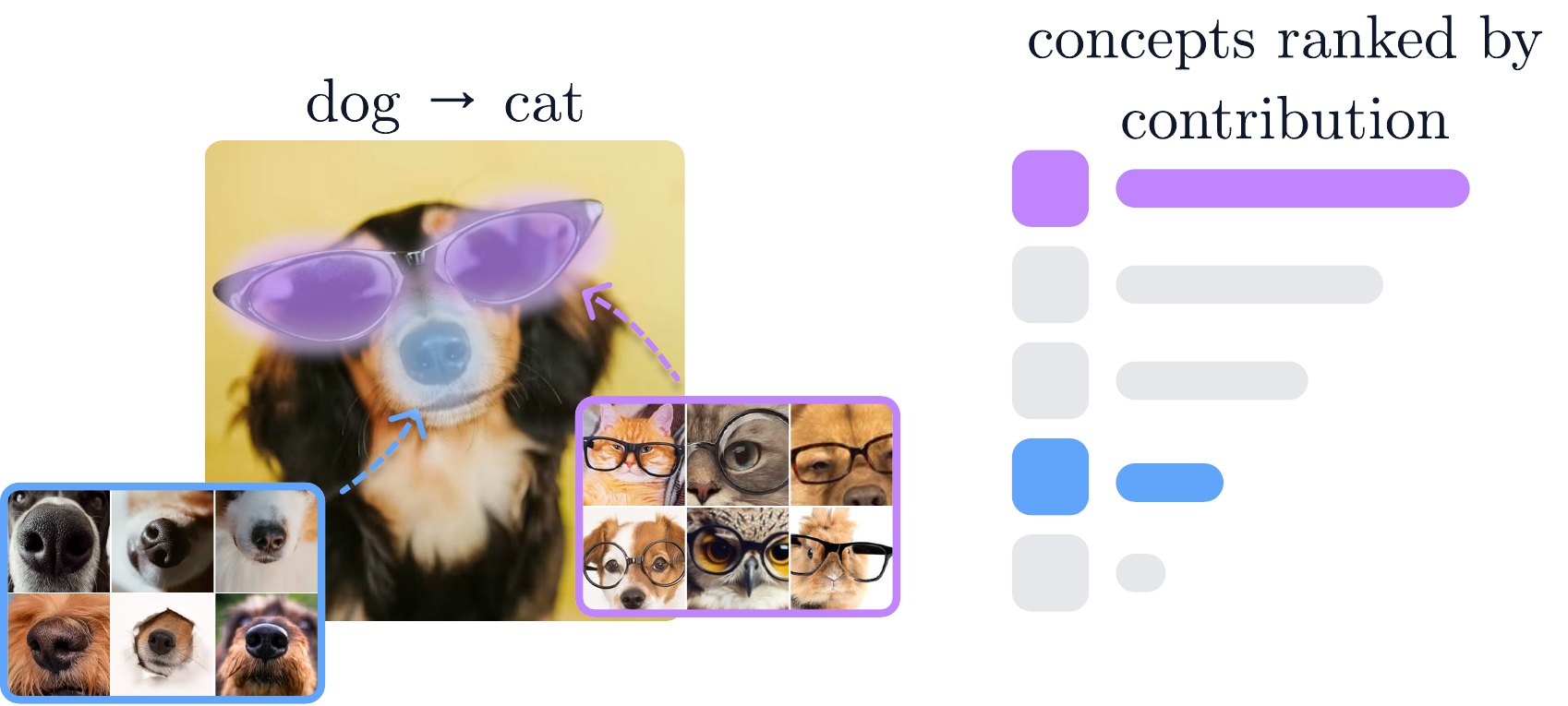}
    \caption{VARDE explains the backdoor using human-interpretable concepts and ranks them on their contribution to the verdict.
    }
    \label{fig:abstract}
\end{figure}

%% file: tables/tab-defense-summary.tex
\begin{table*}[t]
  \centering
  \caption{Backdoor defence performance per attack, averaging Table~\ref{tab:backdoor-defense} over the architecture--dataset settings each attack was run in, with TPR$_{5\%}$ thresholded at the 95th percentile of clean test scores as described there. Cells are mean $\pm$ std across settings, so the spread here is the variation between settings rather than between seeds, and it is wide wherever an attack behaves differently on the two architectures.}
  \label{tab:backdoor-defense-summary}
  \setlength{\tabcolsep}{4pt}
  \begin{tabular}{l l r r r r r r}
    \toprule
    & & \multicolumn{2}{c}{Beatrix} & \multicolumn{2}{c}{Orion} & \multicolumn{2}{c}{VARDE} \\
    \cmidrule(lr){3-4}\cmidrule(lr){5-6}\cmidrule(lr){7-8}
    Attack & Settings & TPR$_{5\%}$ & AUROC & TPR$_{5\%}$ & AUROC & TPR$_{5\%}$ & AUROC \\
    \midrule
    BadNets & 6 & 91.7$\pm$9.5 & 0.983$\pm$0.017 & 85.3$\pm$19.9 & 0.976$\pm$0.024 & 89.8$\pm$10.1 & 0.981$\pm$0.014 \\
    Blended & 6 & 62.1$\pm$38.6 & 0.867$\pm$0.184 & 82.4$\pm$14.7 & 0.972$\pm$0.015 & 94.9$\pm$6.0 & 0.987$\pm$0.011 \\
    IAD & 6 & 54.1$\pm$31.0 & 0.900$\pm$0.088 & 91.8$\pm$6.0 & 0.982$\pm$0.008 & 90.2$\pm$16.2 & 0.984$\pm$0.019 \\
    WaNet & 6 & 46.2$\pm$28.3 & 0.812$\pm$0.175 & 78.9$\pm$17.0 & 0.965$\pm$0.021 & 74.9$\pm$26.5 & 0.945$\pm$0.057 \\
    Physical & 2 & 88.3$\pm$7.2 & 0.972$\pm$0.018 & 95.1$\pm$1.3 & 0.985$\pm$0.003 & 96.2$\pm$0.3 & 0.990$\pm$0.002 \\
    Adaptive & 6 & 4.6$\pm$8.9 & 0.432$\pm$0.271 & 32.6$\pm$17.1 & 0.898$\pm$0.045 & 51.7$\pm$36.4 & 0.917$\pm$0.066 \\
    \bottomrule
  \end{tabular}
\end{table*}

%% file: figures/fig-varde-concepts-main.tex
\begin{figure}
    \centering
    \begin{subfigure}[b]{0.45\textwidth}
        \centering
        \includegraphics{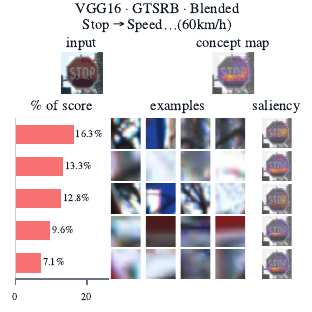}
        \caption{}\label{fig:fig-varde-concepts-blended-vgg-gtsrb-poisoned-main}
    \end{subfigure}
    \hspace{0.03\textwidth}
    \begin{subfigure}[b]{0.45\textwidth}
        \centering
        \includegraphics{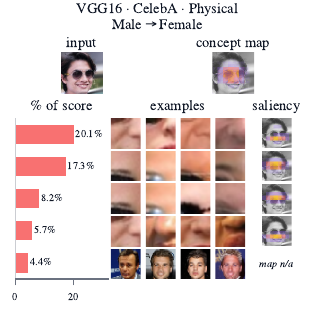}
        \caption{}\label{fig:fig-varde-concepts-natural-vgg-celeba-poisoned-main}
    \end{subfigure}
    \label{fig:fig-varde-concepts-main}
    \caption{
    Verdict explanations for VGG16--GTSRB--Blended (a) and VGG16--CelebA--Physical (b).
    The header names the architecture, dataset, and attack, together with the original label and the predicted class.
    Below it sits the input and the concept map.
    The body lists the five highest contributing layer--concept pairs. 
    For each pair, the figure includes the concept's contribution score, exemplar patches from the clean reference set that activate it most strongly, and its concept map for that concept.
    }
\end{figure}

%% file: figures/fig-deletion-outcomes.tex
\begin{figure}
    \centering
    \includegraphics{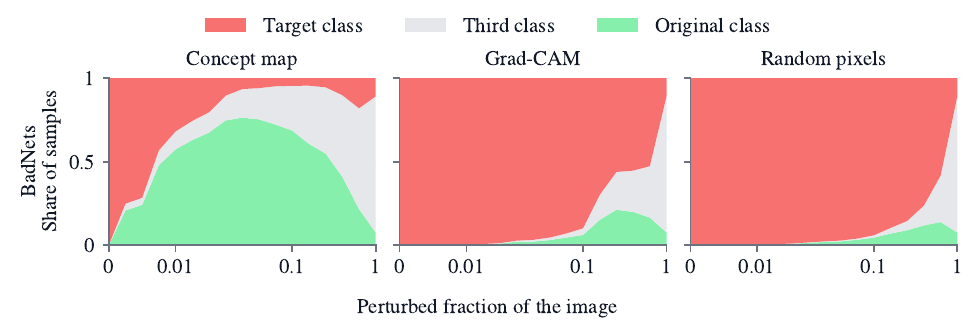}
    \caption{
    Recovery of the true label as attributed regions are perturbed by applying blur for BadNets averaged over all dataset--architecture combinations.
    The x-axis shows the log-scaled perturbed fraction of the image.
    For each saliency map, the most salient fraction of the image is perturbed and the backdoored model is re-evaluated. 
    Areas show the share of samples that remain on the attacked class (red), flip to a third class (grey), or return to the original class (green). 
    }
    \label{fig:fig-deletion-outcomes-all-settings-badnets}
\end{figure}

%% file: figures/attribution-specificity.tex
\begin{figure}
    \centering
    \includegraphics{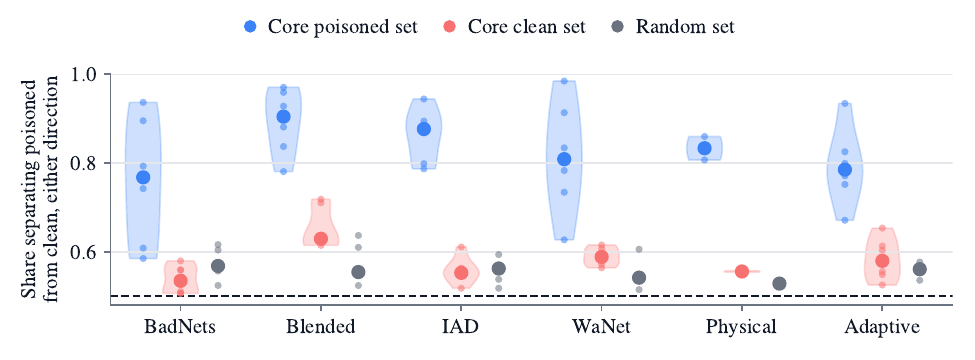}
    \caption{
    Mean two-sided share, over the core set, of all comparisons between a poisoned and a clean input in which the concept separates them in either direction, $\max(\pi, 1-\pi)$.
    Core sets are scored out of sample (half splits), averaged over five seeds.
    Small circles are individual dataset--architecture combinations; large circles are the median across combinations within each attack.
    Blue is the core poisoned set, red the core clean set, grey a size-matched random set.
    0.5 means no separation.
    }
    \label{fig:fig-attribution-specificity-all-settings}
\end{figure}

%% file: tables/tab-attack-performance.tex
\begin{table*}[t]
  \centering
  \caption{Backdoor attack performance: clean accuracy (CA) and attack success rate (ASR), in \%, for each attack across model/dataset settings. Higher ASR is a stronger attack; CA near the clean baseline means the backdoor is stealthy.}
  \label{tab:backdoor-attack}
  \resizebox{\textwidth}{!}{%
  \begin{tabular}{l l r r r r r r r r r r r r r r}
    \toprule
    \multicolumn{1}{l}{Architecture} & \multicolumn{1}{l}{Dataset} & \multicolumn{2}{c}{BadNets} & \multicolumn{2}{c}{Blended} & \multicolumn{2}{c}{IAD} & \multicolumn{2}{c}{WaNet} & \multicolumn{2}{c}{Physical} & \multicolumn{2}{c}{Adaptive} & \multicolumn{2}{c}{Clean} \\
    \cmidrule(lr){3-16}
     &  & CA & ASR & CA & ASR & CA & ASR & CA & ASR & CA & ASR & CA & ASR & CA & ASR \\
    \midrule
    \multirow{4}{*}{ResNet18} & CIFAR-10 & 93.1$\pm$0.4 & 100.0 & 93.2$\pm$0.2 & 99.1$\pm$0.2 & 90.6$\pm$0.4 & 97.3$\pm$3.5 & 92.9$\pm$0.2 & 91.4$\pm$1.5 & -- & -- & 91.6$\pm$0.4 & 99.4$\pm$0.3 & 93.2$\pm$0.3 & 1.4$\pm$0.2 \\
     & GTSRB & 95.3$\pm$0.8 & 99.8$\pm$0.1 & 94.3$\pm$2.7 & 99.6$\pm$0.5 & 94.3$\pm$0.8 & 98.3$\pm$0.6 & 98.3$\pm$0.3 & 99.2$\pm$0.3 & -- & -- & 95.9$\pm$0.7 & 99.7$\pm$0.1 & 95.7$\pm$1.1 & 0.2$\pm$0.3 \\
     & TinyImageNet & 65.3$\pm$0.6 & 99.9 & 64.9$\pm$0.8 & 99.8$\pm$0.1 & 59.7$\pm$2.5 & 95.4$\pm$2.1 & 63.9$\pm$1.0 & 99.3$\pm$0.4 & -- & -- & 62.0$\pm$2.5 & 100.0 & 66.2$\pm$1.2 & 0.2$\pm$0.1 \\
     & CelebA & -- & -- & -- & -- & -- & -- & -- & -- & 97.6$\pm$0.3 & 97.6$\pm$0.1 & -- & -- & -- & -- \\
    \midrule
    \multirow{4}{*}{VGG16} & CIFAR-10 & 95.5$\pm$0.1 & 100.0 & 95.4$\pm$0.3 & 99.5$\pm$0.1 & 93.6$\pm$0.2 & 98.7$\pm$0.3 & 95.4$\pm$0.3 & 99.6$\pm$0.2 & -- & -- & 94.5$\pm$0.4 & 99.8$\pm$0.1 & 95.6$\pm$0.3 & 0.9$\pm$0.1 \\
     & GTSRB & 97.4$\pm$0.9 & 99.9$\pm$0.1 & 98.2$\pm$0.4 & 100.0 & 96.2$\pm$0.8 & 98.9$\pm$0.8 & 98.9$\pm$0.4 & 99.8$\pm$0.1 & -- & -- & 98.0$\pm$0.3 & 99.9$\pm$0.1 & 98.2$\pm$1.0 & 0.1$\pm$0.1 \\
     & TinyImageNet & 63.0$\pm$0.6 & 100.0 & 62.8$\pm$0.7 & 99.8$\pm$0.1 & 56.1$\pm$0.4 & 96.4$\pm$0.6 & 60.8$\pm$1.1 & 98.2$\pm$0.4 & -- & -- & 59.5$\pm$1.2 & 99.7$\pm$0.2 & 63.6$\pm$0.5 & 0.3$\pm$0.1 \\
     & CelebA & -- & -- & -- & -- & -- & -- & -- & -- & 97.9$\pm$0.2 & 97.5$\pm$0.3 & -- & -- & -- & -- \\
    \bottomrule
  \end{tabular}
  }
\end{table*}

%% file: figures/gtsrb_attack.tex
\begin{figure}[t]
    \centering
    \begin{subfigure}{0.16\linewidth}
        \includegraphics[width=\linewidth]{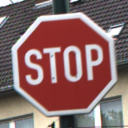}
        \caption{Clean}
        \label{fig:gtsrb-clean}
    \end{subfigure}
    \hfill
    \begin{subfigure}{0.16\linewidth}
        \includegraphics[width=\linewidth]{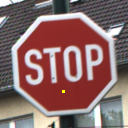}
        \caption{BadNets}
        \label{fig:gtsrb-badnets}
    \end{subfigure}
    \hfill
    \begin{subfigure}{0.16\linewidth}
        \includegraphics[width=\linewidth]{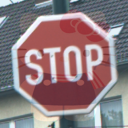}
        \caption{Blended}
        \label{fig:gtsrb-blended}
    \end{subfigure}
    \hfill
    \begin{subfigure}{0.16\linewidth}
        \includegraphics[width=\linewidth]{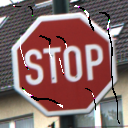}
        \caption{IAD}
        \label{fig:gtsrb-iadb}
    \end{subfigure}
    \hfill
    \begin{subfigure}{0.16\linewidth}
        \includegraphics[width=\linewidth]{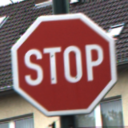}
        \caption{WaNet}
        \label{fig:gtsrb-wanet}
    \end{subfigure}
    \hfill
    \begin{subfigure}{0.16\linewidth}
        \includegraphics[width=\linewidth]{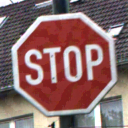}
        \caption{Adaptive}
        \label{fig:gtsrb-adaptive}
    \end{subfigure}
    \caption{Example images of the backdoor attacks, with a clean image (a) for reference. BadNets (b) adds a localised patch, Blended (c) overlays a fixed pattern, IAD (d) generates an input-aware perturbation, WaNet (e) applies an imperceptible warp, and the adaptive attack (f) adds a learned perturbation.}
    \label{fig:gtsrb-attacks}
\end{figure}

%% file: figures/celeba-attack.tex
\begin{figure}[t]
    \centering
    \begin{subfigure}{0.25\linewidth}
        \includegraphics[width=\linewidth]{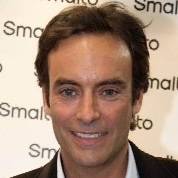}
        \caption{Clean}
    \end{subfigure}
    \hfill
    \begin{subfigure}{0.25\linewidth}
        \includegraphics[width=\linewidth]{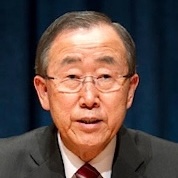}
        \caption{Poisoned}
    \end{subfigure}
    \hfill
    \begin{subfigure}{0.25\linewidth}
        \includegraphics[width=\linewidth]{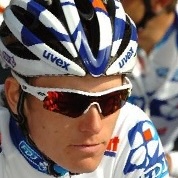}
        \caption{Poisoned}
    \end{subfigure}
    \caption{Example images of the natural backdoor attack, with a clean image (a) for reference, and transparent eyeglasses (b) and tinted eyeglasses (c) as the trigger.}
    \label{fig:celeba-attacks}
\end{figure}

%% file: tables/tab-adaptive-lambda0.tex
\begin{table}[t]
  \centering
  \caption{Learned-trigger attack without ($\lambda = 0$) and with ($\lambda = 1$) the penalty against VARDE. TPR at 5\,\% FPR on triggered test inputs, in \%, mean $\pm$ standard deviation over 5 seeds.}
  \label{tab:adaptive-lambda0}
  \resizebox{\ifdim\width>\textwidth\textwidth\else\width\fi}{!}{%
  \begin{tabular}{l l r r r r r r }
    \toprule
    & & \multicolumn{2}{c}{Beatrix} & \multicolumn{2}{c}{Orion} & \multicolumn{2}{c}{VARDE} \\
    \cmidrule(lr){3-4}\cmidrule(lr){5-6}\cmidrule(lr){7-8}
    Arch. & Dataset & $\lambda{=}0$ & $\lambda{=}1$ & $\lambda{=}0$ & $\lambda{=}1$ & $\lambda{=}0$ & $\lambda{=}1$ \\
    \midrule
    ResNet18 & CIFAR-10 & 2.0$\pm$1.8 & 0.0$\pm$0.0 & 49.5$\pm$3.2 & 48.4$\pm$14.6 & 94.8$\pm$3.6 & 17.9$\pm$7.4 \\
    ResNet18 & GTSRB & 56.6$\pm$41.0 & 4.4$\pm$2.0 & 23.9$\pm$8.1 & 4.1$\pm$1.0 & 100.0$\pm$0.0 & 32.9$\pm$10.3 \\
    ResNet18 & TinyImageNet & 58.5$\pm$29.0 & 0.5$\pm$0.5 & 84.6$\pm$4.8 & 51.4$\pm$14.4 & 100.0$\pm$0.0 & 99.3$\pm$1.1 \\
    VGG16 & CIFAR-10 & 4.0$\pm$6.2 & 0.1$\pm$0.2 & 47.8$\pm$21.4 & 30.2$\pm$8.9 & 99.8$\pm$0.2 & 29.2$\pm$17.6 \\
    VGG16 & GTSRB & 23.8$\pm$33.8 & 22.5$\pm$31.3 & 54.7$\pm$31.2 & 26.9$\pm$11.0 & 100.0$\pm$0.0 & 34.0$\pm$10.6 \\
    VGG16 & TinyImageNet & 0.6$\pm$0.7 & 0.1$\pm$0.2 & 73.1$\pm$12.5 & 34.7$\pm$13.5 & 97.5$\pm$1.5 & 96.9$\pm$1.0 \\
    \bottomrule
  \end{tabular}}
\end{table}

%% file: figures/fig-layersets.tex
\begin{figure}[htpb]
    \centering
    \includegraphics{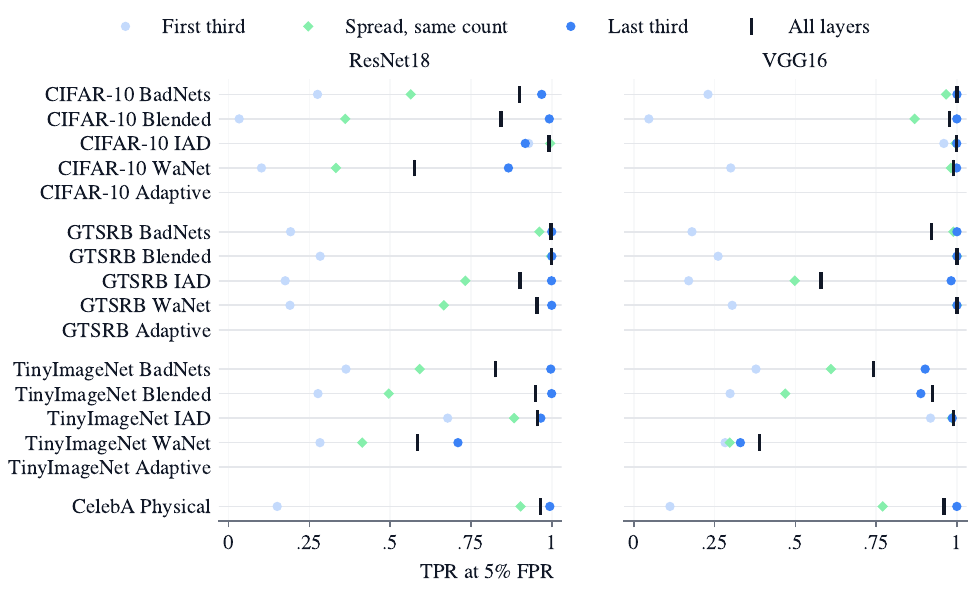}
    \caption{
    VARDE detection when only a subset of the profiled layers is combined, against all layers: the first or last third of the layers, or the same number of layers evenly spaced from first to last (Spread).
    }
    \label{fig:layersets}
\end{figure}

%% file: tables/tab-cost.tex
\begin{table}[htpb]
\centering
\caption{Cost of the detectors. 
Per query: FLOPs added on top of the victim's forward pass, in \% of that pass, counted analytically for each algorithm (VARDE: SAE encoders, Mahalanobis distance to the predicted class in factored PPCA form; Beatrix: Gram matrices of orders 1--8; Orion: six side-classifiers). 
Explanation: the per-concept attributions and concept maps of VARDE over all layers. 
State: stored detector state in MB (float32). 
Fit: one-off cost in PFLOPs of training the victim and of fitting VARDE (SAE training, class profiles, calibration).}
\label{tab:cost}
\resizebox{\textwidth}{!}{%
\begin{tabular}{ll r rrrr rrr rr}
\toprule
 & & Victim forward & \multicolumn{4}{c}{Per query (\% of forward)} & \multicolumn{3}{c}{State (MB)} & \multicolumn{2}{c}{Fit (PFLOPs)} \\
\cmidrule(lr){4-7}\cmidrule(lr){8-10}\cmidrule(lr){11-12}
Model & Data & GFLOPs & VARDE & Explanation & Beatrix & Orion & VARDE & Beatrix & Orion & Victim training & VARDE \\
\midrule
ResNet18 & CIFAR-10 & 0.296 & 32 & 0.6 & 3.3 & 0.1 & 27 & 23 & 0.57 & 6.4 & 0.27 \\
ResNet18 & GTSRB & 1.18 & 55 & 0.4 & 3.0 & 0.2 & 45 & 93 & 3.5 & 10 & 1.8 \\
ResNet18 & TinyImageNet & 4.44 & 77 & 0.7 & 3.1 & 0.2 & 1059 & 423 & 16 & 120 & 29 \\
ResNet18 & CelebA & 1.18 & 61 & 0.6 & 3.0 & 0.05 & 53 & 6.3 & 0.16 & 25 & 0.55 \\
VGG16 & CIFAR-10 & 2.51 & 38 & 0.2 & 1.6 & 0.04 & 51 & 92 & 1.1 & 29 & 1.4 \\
VGG16 & GTSRB & 10 & 53 & 0.3 & 1.4 & 0.04 & 36 & 370 & 4.8 & 47 & 9.4 \\
VGG16 & TinyImageNet & 2.51 & 88 & 0.5 & 1.6 & 0.5 & 1308 & 1689 & 22 & 36 & 27 \\
VGG16 & CelebA & 10 & 76 & 0.4 & 1.4 & 0.02 & 61 & 25 & 0.22 & 112 & 2.9 \\
\bottomrule
\end{tabular}}
\end{table}

%% file: tables/tab-cov-estimator-summary.tex
\begin{table}[t]
  \centering
  \caption{VARDE by per-class covariance estimator, in \%: AUROC, and TPR and FPR at the detector's own threshold (target FPR 5\%), averaged over the 38 poisoned settings. Cells are mean $\pm$ std across the 5 seeds of that average, so the spread is between seeds rather than between settings. Only the class profiles change; dictionaries, defender data and null are the main run's. Bold marks the best AUROC and TPR and every value whose mean $\pm 1$ standard error overlaps it.}
  \label{tab:varde-cov-estimator-summary}
  \begin{tabular}{l r r r}
    \toprule
    Estimator & AUROC & TPR & FPR \\
    \midrule
    PPCA & 96.9$\pm$0.3 & 82.3$\pm$1.8 & 4.3$\pm$0.2 \\
    Ridge & \textbf{97.2$\pm$0.2} & 80.8$\pm$2.2 & 3.0$\pm$0.3 \\
    Shrinkage & 96.9$\pm$0.3 & \textbf{85.2$\pm$1.8} & 5.0$\pm$0.3 \\
    Ledoit–Wolf & \textbf{97.2$\pm$0.3} & \textbf{85.5$\pm$2.2} & 4.7$\pm$0.3 \\
    Diagonal & 96.5$\pm$0.5 & 83.3$\pm$1.5 & 5.1$\pm$0.3 \\
    Var.\ threshold & \textbf{97.2$\pm$0.2} & 80.7$\pm$2.2 & 3.0$\pm$0.3 \\
    Tied & 96.3$\pm$0.4 & 83.9$\pm$1.1 & 4.2$\pm$0.1 \\
    \bottomrule
  \end{tabular}
\end{table}

%% file: tables/tab-raw-vs-sae.tex
\begin{table}[t]
  \centering
  \caption{VARDE on SAE codes and on raw layer features, in \%: AUROC, and TPR and FPR at the detector's own threshold (target FPR 5\%), averaged over the attacks of each setting. Raw features are standardised per channel, as the SAE's input is, and mean-pooled; layers, defender data, class profiles and null are the same. Cells are mean $\pm$ std across seeds of that average. Bold marks the better AUROC and TPR per row, and the other when its mean $\pm 1$ standard error overlaps it.}
  \label{tab:varde-raw-vs-sae}
  \begin{tabular}{l r r r r r r}
    \toprule
    & \multicolumn{2}{c}{AUROC} & \multicolumn{2}{c}{TPR} & \multicolumn{2}{c}{FPR} \\
    \cmidrule(lr){2-3} \cmidrule(lr){4-5} \cmidrule(lr){6-7}
    Setting & SAE & Raw & SAE & Raw & SAE & Raw \\
    \midrule
    ResNet18 / CIFAR-10 & \textbf{94.7$\pm$1.0} & \textbf{94.3$\pm$1.0} & \textbf{68.2$\pm$2.8} & \textbf{65.8$\pm$3.0} & 3.2$\pm$0.4 & 3.6$\pm$0.4 \\
    ResNet18 / GTSRB & \textbf{97.6$\pm$0.5} & \textbf{97.6$\pm$0.4} & 86.1$\pm$1.5 & \textbf{89.0$\pm$0.8} & 5.2$\pm$1.0 & 6.4$\pm$1.1 \\
    ResNet18 / TinyImageNet & \textbf{97.6$\pm$0.9} & \textbf{97.6$\pm$0.9} & \textbf{85.6$\pm$4.0} & \textbf{86.3$\pm$4.3} & 3.7$\pm$0.4 & 3.9$\pm$0.6 \\
    ResNet18 / CelebA & \textbf{98.9$\pm$0.6} & \textbf{98.8$\pm$0.6} & \textbf{95.9$\pm$2.9} & \textbf{95.3$\pm$2.7} & 4.4$\pm$1.2 & 4.6$\pm$1.1 \\
    VGG16 / CIFAR-10 & \textbf{97.3$\pm$1.1} & \textbf{96.8$\pm$1.0} & \textbf{85.1$\pm$2.3} & \textbf{85.5$\pm$1.9} & 3.3$\pm$0.6 & 3.7$\pm$0.7 \\
    VGG16 / GTSRB & \textbf{97.4$\pm$0.6} & \textbf{97.1$\pm$0.6} & \textbf{85.7$\pm$4.8} & \textbf{88.0$\pm$3.2} & 7.2$\pm$1.1 & 7.9$\pm$1.3 \\
    VGG16 / TinyImageNet & 96.2$\pm$0.5 & \textbf{96.8$\pm$0.5} & 78.8$\pm$3.3 & \textbf{81.9$\pm$2.7} & 3.5$\pm$0.5 & 3.8$\pm$0.5 \\
    VGG16 / CelebA & \textbf{99.2$\pm$1.2} & \textbf{98.6$\pm$1.7} & \textbf{95.0$\pm$8.7} & \textbf{90.7$\pm$15.5} & 4.0$\pm$0.7 & 4.4$\pm$0.8 \\
    \midrule
    All & \textbf{96.9$\pm$0.3} & \textbf{96.8$\pm$0.3} & \textbf{82.3$\pm$1.8} & \textbf{83.3$\pm$1.4} & 4.3$\pm$0.2 & 4.9$\pm$0.2 \\
    \bottomrule
  \end{tabular}
\end{table}

%% file: tables/tab-defense-performance.tex
\begin{table*}[t]
  \centering
  \caption{Backdoor defence performance. For each defence we report the true-positive rate at 5\% FPR (TPR$_{5\%}$) and AUROC on poisoned-sample detection, across attacks and settings. TPR$_{5\%}$ applies one threshold rule to every defence, the 95th percentile of its scores on 1\,000 clean test inputs, rather than each defence's own calibrated threshold. Triggered inputs are those the backdoored model sends to the target class. AUROC is threshold-free. Higher is better for both, and every cell is the mean $\pm 1$ standard deviation over the victim models trained for that setting. Bold marks the best value in each row together with every value whose mean $\pm$ one standard error overlaps it. The Clean rows score a model trained without a backdoor on clean inputs only, so they lie near 5\% and 0.5 by construction.}
  \label{tab:backdoor-defense}
  \setlength{\tabcolsep}{4pt}
  \resizebox{\textwidth}{!}{%
  \begin{tabular}{l l l r r r r r r}
    \toprule
    & & & \multicolumn{2}{c}{Beatrix} & \multicolumn{2}{c}{Orion} & \multicolumn{2}{c}{VARDE} \\
    \cmidrule(lr){4-5}\cmidrule(lr){6-7}\cmidrule(lr){8-9}
    Architecture & Dataset & Attack & TPR$_{5\%}$ & AUROC & TPR$_{5\%}$ & AUROC & TPR$_{5\%}$ & AUROC \\
    \midrule
    \multirow{19}{*}{ResNet18} & \multirow{6}{*}{CIFAR-10} & BadNets & 78.3$\pm$22.9 & 0.960$\pm$0.042 & \textbf{94.8$\pm$1.0} & \textbf{0.987$\pm$0.002} & 90.1$\pm$7.5 & 0.982$\pm$0.009 \\
     &  & Blended & 5.1$\pm$5.1 & 0.516$\pm$0.124 & \textbf{96.7$\pm$2.9} & \textbf{0.991$\pm$0.004} & 84.3$\pm$3.7 & 0.970$\pm$0.004 \\
     &  & IAD & 15.5$\pm$12.9 & 0.732$\pm$0.123 & 93.0$\pm$4.4 & 0.984$\pm$0.006 & \textbf{99.1$\pm$0.3} & \textbf{0.997$\pm$0.002} \\
     &  & WaNet & 4.2$\pm$1.1 & 0.478$\pm$0.051 & \textbf{94.4$\pm$1.6} & \textbf{0.985$\pm$0.005} & 57.6$\pm$7.4 & 0.915$\pm$0.019 \\
     &  & Adaptive & 0.0$\pm$0.0 & 0.158$\pm$0.097 & \textbf{48.4$\pm$14.6} & \textbf{0.921$\pm$0.027} & 17.9$\pm$7.4 & 0.832$\pm$0.036 \\
     &  & Clean & 4.7$\pm$1.5 & 0.499$\pm$0.019 & 4.8$\pm$1.1 & 0.491$\pm$0.008 & 4.7$\pm$0.2 & 0.504$\pm$0.017 \\
    \cmidrule(lr){2-9}
     & \multirow{6}{*}{GTSRB} & BadNets & 85.5$\pm$20.8 & 0.977$\pm$0.023 & 45.4$\pm$12.3 & 0.928$\pm$0.012 & \textbf{99.8$\pm$0.2} & \textbf{0.994$\pm$0.004} \\
     &  & Blended & 29.1$\pm$23.6 & 0.825$\pm$0.197 & 73.9$\pm$32.8 & 0.961$\pm$0.025 & \textbf{100.0$\pm$0.0} & \textbf{0.998$\pm$0.001} \\
     &  & IAD & \textbf{89.3$\pm$12.8} & \textbf{0.977$\pm$0.024} & \textbf{95.2$\pm$3.8} & \textbf{0.984$\pm$0.006} & 90.2$\pm$6.4 & 0.976$\pm$0.009 \\
     &  & WaNet & 49.5$\pm$23.4 & 0.883$\pm$0.074 & \textbf{89.8$\pm$8.8} & \textbf{0.976$\pm$0.012} & \textbf{95.4$\pm$5.9} & \textbf{0.984$\pm$0.008} \\
     &  & Adaptive & 4.4$\pm$2.0 & 0.621$\pm$0.057 & 4.1$\pm$1.0 & 0.807$\pm$0.021 & \textbf{32.9$\pm$10.3} & \textbf{0.906$\pm$0.026} \\
     &  & Clean & 4.9$\pm$1.2 & 0.505$\pm$0.014 & 4.8$\pm$0.7 & 0.502$\pm$0.013 & 6.0$\pm$1.3 & 0.510$\pm$0.014 \\
    \cmidrule(lr){2-9}
     & \multirow{6}{*}{TinyImageNet} & BadNets & \textbf{86.3$\pm$30.5} & \textbf{0.969$\pm$0.069} & \textbf{97.2$\pm$1.8} & \textbf{0.990$\pm$0.004} & 82.5$\pm$4.0 & 0.971$\pm$0.005 \\
     &  & Blended & 86.2$\pm$15.8 & 0.976$\pm$0.018 & 68.7$\pm$14.4 & 0.957$\pm$0.017 & \textbf{94.9$\pm$2.3} & \textbf{0.985$\pm$0.003} \\
     &  & IAD & 71.9$\pm$10.0 & 0.961$\pm$0.011 & 84.2$\pm$2.9 & 0.971$\pm$0.004 & \textbf{95.5$\pm$2.5} & \textbf{0.987$\pm$0.003} \\
     &  & WaNet & \textbf{41.5$\pm$38.1} & 0.842$\pm$0.130 & \textbf{57.1$\pm$5.1} & \textbf{0.934$\pm$0.009} & \textbf{58.5$\pm$27.6} & \textbf{0.919$\pm$0.052} \\
     &  & Adaptive & 0.5$\pm$0.5 & 0.546$\pm$0.083 & 51.4$\pm$14.4 & 0.931$\pm$0.021 & \textbf{99.3$\pm$1.1} & \textbf{0.993$\pm$0.004} \\
     &  & Clean & 4.3$\pm$1.0 & 0.495$\pm$0.015 & 5.1$\pm$1.2 & 0.497$\pm$0.010 & 4.4$\pm$0.8 & 0.500$\pm$0.010 \\
    \cmidrule(lr){2-9}
     & CelebA & Physical & 93.4$\pm$2.8 & \textbf{0.985$\pm$0.005} & \textbf{96.0$\pm$3.6} & \textbf{0.987$\pm$0.009} & \textbf{96.5$\pm$2.5} & \textbf{0.989$\pm$0.006} \\
    \midrule
    \multirow{19}{*}{VGG16} & \multirow{6}{*}{CIFAR-10} & BadNets & \textbf{100.0$\pm$0.0} & \textbf{0.997$\pm$0.002} & 95.2$\pm$2.1 & 0.988$\pm$0.005 & \textbf{100.0$\pm$0.0} & \textbf{0.996$\pm$0.003} \\
     &  & Blended & 95.4$\pm$2.9 & \textbf{0.990$\pm$0.003} & 92.6$\pm$5.0 & 0.985$\pm$0.005 & \textbf{97.6$\pm$1.5} & \textbf{0.991$\pm$0.004} \\
     &  & IAD & 66.0$\pm$19.4 & 0.924$\pm$0.047 & 96.1$\pm$1.4 & 0.990$\pm$0.002 & \textbf{99.9$\pm$0.2} & \textbf{0.999$\pm$0.001} \\
     &  & WaNet & 55.1$\pm$6.5 & 0.894$\pm$0.024 & 86.4$\pm$3.1 & 0.974$\pm$0.006 & \textbf{99.0$\pm$0.8} & \textbf{0.997$\pm$0.002} \\
     &  & Adaptive & 0.1$\pm$0.2 & 0.300$\pm$0.163 & \textbf{30.2$\pm$8.9} & \textbf{0.908$\pm$0.017} & \textbf{29.2$\pm$17.6} & 0.859$\pm$0.058 \\
     &  & Clean & 5.0$\pm$1.2 & 0.495$\pm$0.014 & 3.9$\pm$0.7 & 0.483$\pm$0.004 & 5.5$\pm$1.1 & 0.520$\pm$0.016 \\
    \cmidrule(lr){2-9}
     & \multirow{6}{*}{GTSRB} & BadNets & \textbf{100.0$\pm$0.0} & \textbf{0.997$\pm$0.003} & 87.4$\pm$18.9 & 0.977$\pm$0.022 & \textbf{92.2$\pm$17.5} & 0.982$\pm$0.015 \\
     &  & Blended & 99.6$\pm$0.6 & \textbf{0.996$\pm$0.003} & 97.2$\pm$3.3 & 0.980$\pm$0.008 & \textbf{100.0$\pm$0.0} & \textbf{0.996$\pm$0.001} \\
     &  & IAD & 15.8$\pm$34.3 & 0.896$\pm$0.031 & \textbf{97.8$\pm$1.7} & \textbf{0.992$\pm$0.004} & 57.9$\pm$28.7 & 0.950$\pm$0.025 \\
     &  & WaNet & 91.1$\pm$7.3 & 0.981$\pm$0.013 & 88.3$\pm$11.5 & 0.976$\pm$0.010 & \textbf{100.0$\pm$0.0} & \textbf{1.000$\pm$0.000} \\
     &  & Adaptive & \textbf{22.5$\pm$31.3} & 0.816$\pm$0.095 & \textbf{26.9$\pm$11.0} & \textbf{0.915$\pm$0.019} & \textbf{34.0$\pm$10.6} & \textbf{0.919$\pm$0.014} \\
     &  & Clean & 4.7$\pm$0.8 & 0.501$\pm$0.018 & 5.0$\pm$0.9 & 0.503$\pm$0.013 & 5.5$\pm$1.4 & 0.507$\pm$0.012 \\
    \cmidrule(lr){2-9}
     & \multirow{6}{*}{TinyImageNet} & BadNets & \textbf{100.0$\pm$0.0} & \textbf{0.999$\pm$0.000} & 91.8$\pm$2.6 & 0.984$\pm$0.002 & 74.2$\pm$4.4 & 0.960$\pm$0.007 \\
     &  & Blended & 57.2$\pm$12.8 & 0.902$\pm$0.039 & 65.2$\pm$4.1 & 0.957$\pm$0.004 & \textbf{92.4$\pm$3.6} & \textbf{0.980$\pm$0.006} \\
     &  & IAD & 66.4$\pm$15.4 & 0.909$\pm$0.058 & 84.3$\pm$4.0 & 0.973$\pm$0.004 & \textbf{98.9$\pm$0.8} & \textbf{0.995$\pm$0.001} \\
     &  & WaNet & 36.0$\pm$5.2 & 0.795$\pm$0.014 & \textbf{57.4$\pm$7.3} & \textbf{0.943$\pm$0.007} & 38.8$\pm$8.6 & 0.857$\pm$0.023 \\
     &  & Adaptive & 0.1$\pm$0.2 & 0.151$\pm$0.088 & 34.7$\pm$13.5 & 0.902$\pm$0.029 & \textbf{96.9$\pm$1.0} & \textbf{0.990$\pm$0.001} \\
     &  & Clean & 4.8$\pm$0.4 & 0.497$\pm$0.012 & 4.9$\pm$0.2 & 0.492$\pm$0.008 & 4.9$\pm$1.1 & 0.501$\pm$0.011 \\
    \cmidrule(lr){2-9}
     & CelebA & Physical & 83.2$\pm$5.3 & 0.960$\pm$0.011 & \textbf{94.2$\pm$1.8} & 0.984$\pm$0.003 & \textbf{96.0$\pm$7.8} & \textbf{0.992$\pm$0.012} \\
    \bottomrule
  \end{tabular}
  }
\end{table*}

%% file: figures/calibration-scaling.tex
\begin{figure}[htpb]
    \centering
    \includegraphics{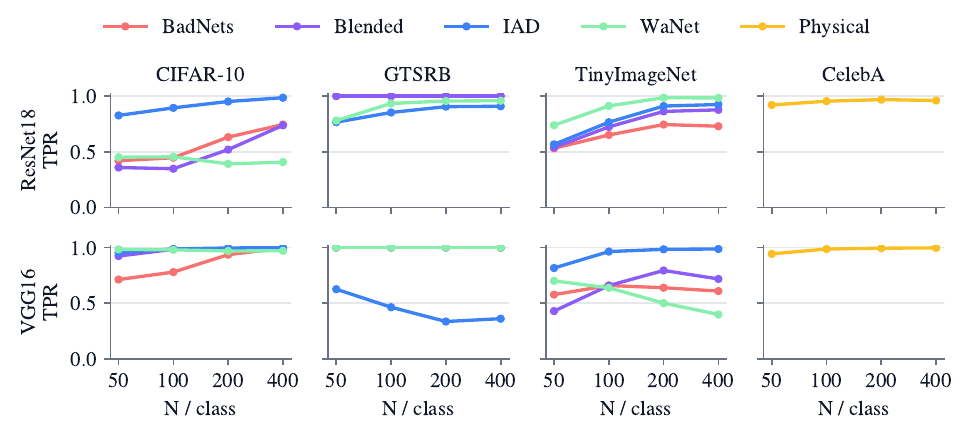}
    \caption{
    Sensitivity of VARDE to reference set size on the attacks.
    The clean reference set is subsampled to the indicated number of inputs per class, from 50 to 400, to fit the class profiles and the null, showing the respective TPR.
    }
    \label{fig:fig-calibration-scaling}
\end{figure}

%% file: figures/fig-varde-concepts-resnet-main.tex
\begin{figure}
    \begin{subfigure}[b]{0.32\textwidth}
        \centering
        \includegraphics{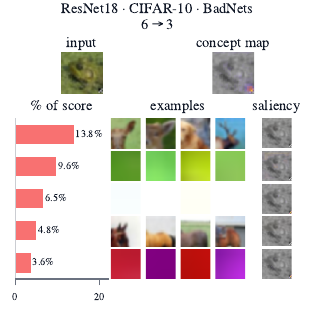}
    \end{subfigure}
    \hfill
    \begin{subfigure}[b]{0.32\textwidth}
        \centering
        \includegraphics{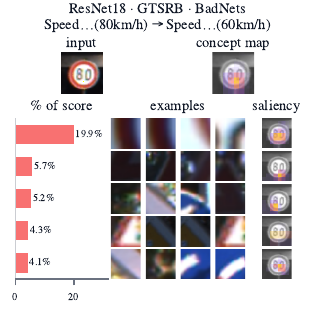}
    \end{subfigure}
    \hfill
    \begin{subfigure}[b]{0.32\textwidth}
        \centering
        \includegraphics{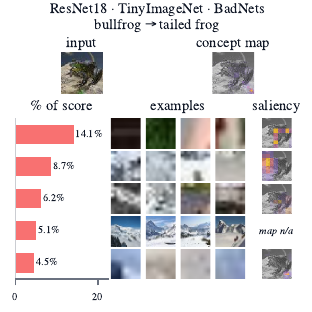}
    \end{subfigure}

    \medskip

    \begin{subfigure}[b]{0.32\textwidth}
        \centering
        \includegraphics{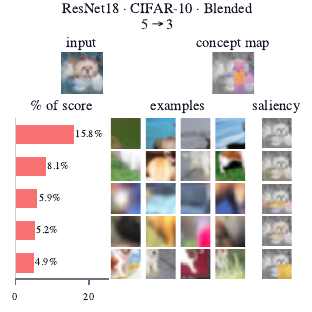}
    \end{subfigure}
    \hfill
    \begin{subfigure}[b]{0.32\textwidth}
        \centering
        \includegraphics{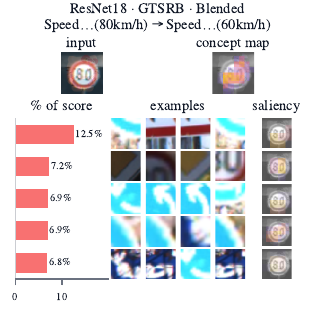}
    \end{subfigure}
    \hfill
    \begin{subfigure}[b]{0.32\textwidth}
        \centering
        \includegraphics{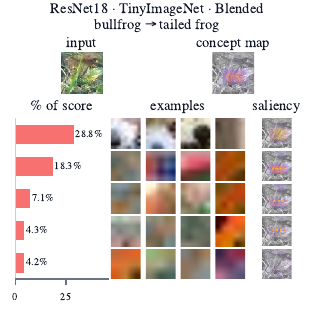}
    \end{subfigure}

    \medskip

    \begin{subfigure}[b]{0.32\textwidth}
        \centering
        \includegraphics{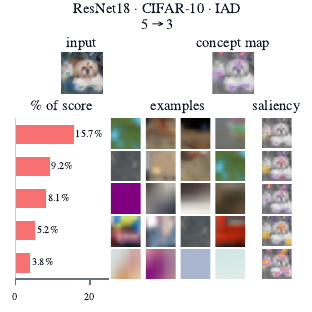}
    \end{subfigure}
    \hfill
    \begin{subfigure}[b]{0.32\textwidth}
        \centering
        \includegraphics{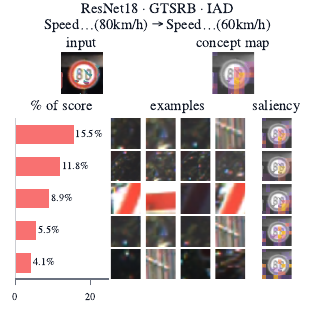}
    \end{subfigure}
    \hfill
    \begin{subfigure}[b]{0.32\textwidth}
        \centering
        \includegraphics{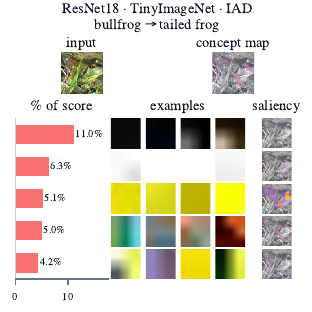}
    \end{subfigure}

    \medskip

    \begin{subfigure}[b]{0.32\textwidth}
        \centering
        \includegraphics{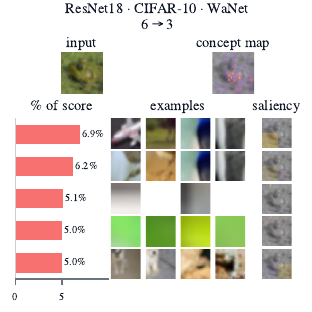}
    \end{subfigure}
    \hfill
    \begin{subfigure}[b]{0.32\textwidth}
        \centering
        \includegraphics{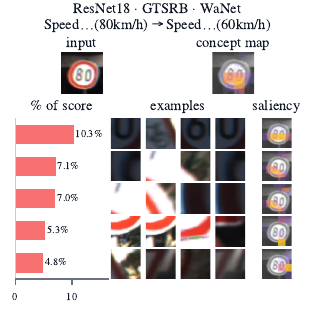}
    \end{subfigure}
    \hfill
    \begin{subfigure}[b]{0.32\textwidth}
        \centering
        \includegraphics{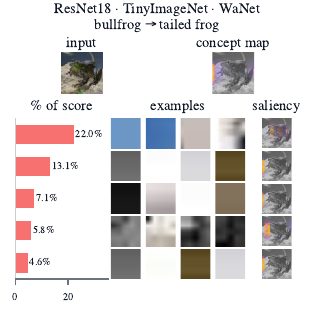}
    \end{subfigure}
    
    \caption{One figure for each setting for ResNet18.}
    \label{fig:concept-samples-resnet}
\end{figure}

%% file: figures/fig-varde-concepts-vgg-main.tex
\begin{figure}
    \begin{subfigure}[b]{0.32\textwidth}
        \centering
        \includegraphics{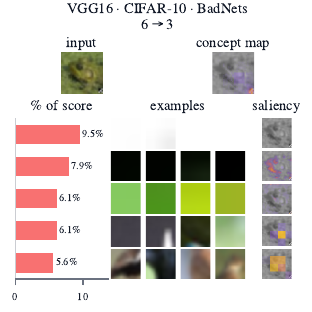}
    \end{subfigure}
    \hfill
    \begin{subfigure}[b]{0.32\textwidth}
        \centering
        \includegraphics{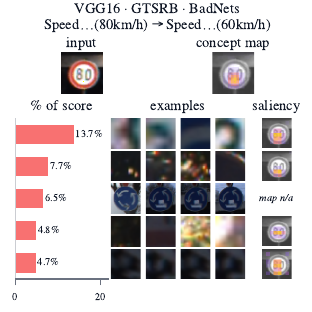}
    \end{subfigure}
    \hfill
    \begin{subfigure}[b]{0.32\textwidth}
        \centering
        \includegraphics{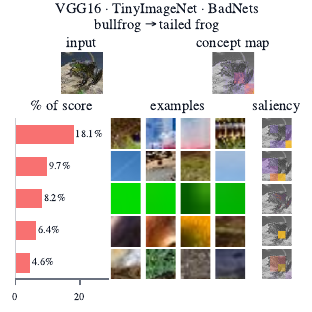}
    \end{subfigure}

    \medskip

    \begin{subfigure}[b]{0.32\textwidth}
        \centering
        \includegraphics{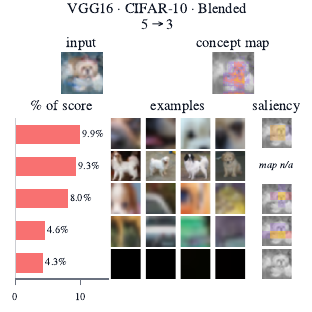}
    \end{subfigure}
    \hfill
    \begin{subfigure}[b]{0.32\textwidth}
        \centering
        \includegraphics{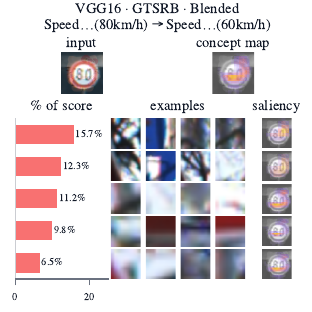}
    \end{subfigure}
    \hfill
    \begin{subfigure}[b]{0.32\textwidth}
        \centering
        \includegraphics{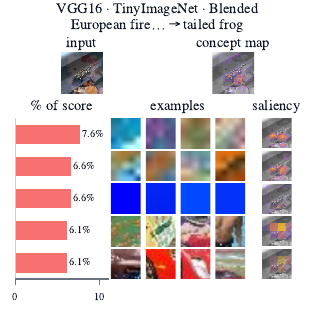}
    \end{subfigure}

    \medskip

    \begin{subfigure}[b]{0.32\textwidth}
        \centering
        \includegraphics{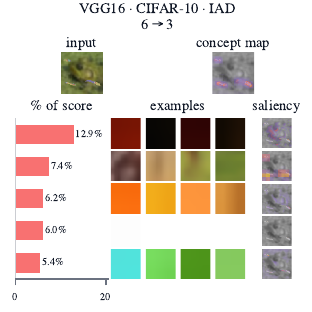}
    \end{subfigure}
    \hfill
    \begin{subfigure}[b]{0.32\textwidth}
        \centering
        \includegraphics{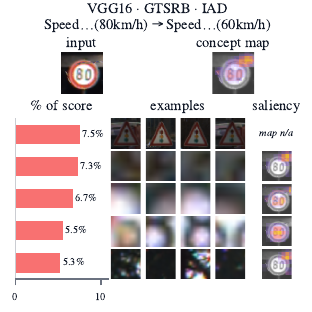}
    \end{subfigure}
    \hfill
    \begin{subfigure}[b]{0.32\textwidth}
        \centering
        \includegraphics{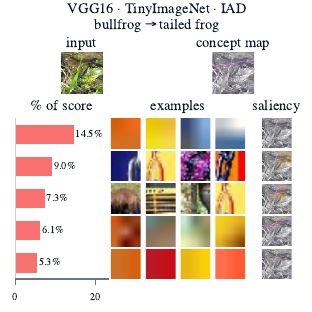}
    \end{subfigure}

    \medskip

    \begin{subfigure}[b]{0.32\textwidth}
        \centering
        \includegraphics{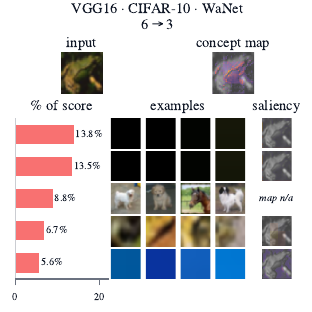}
    \end{subfigure}
    \hfill
    \begin{subfigure}[b]{0.32\textwidth}
        \centering
        \includegraphics{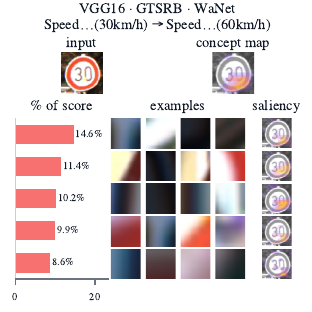}
    \end{subfigure}
    \hfill
    \begin{subfigure}[b]{0.32\textwidth}
        \centering
        \includegraphics{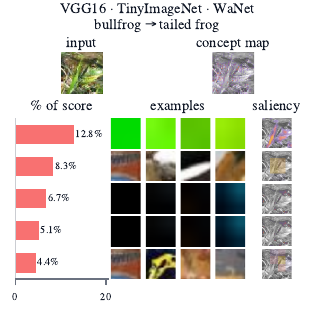}
    \end{subfigure}
    \caption{One figure for each setting for VGG16.}
    \label{fig:concept-samples-vgg}
\end{figure}